\documentclass[10pt,twocolumn,letterpaper]{article}

\PassOptionsToPackage{table}{xcolor}
\usepackage[pagenumbers]{cvpr}

\usepackage{amsmath,amsfonts,bm}

\def\eqref#1{equation~\ref{#1}}

\def\1{\bm{1}}

\DeclareMathAlphabet{\mathsfit}{\encodingdefault}{\sfdefault}{m}{sl}
\SetMathAlphabet{\mathsfit}{bold}{\encodingdefault}{\sfdefault}{bx}{n}

\usepackage{multirow}
\usepackage{float}

\definecolor{bestgreen}{RGB}{198,224,180}
\definecolor{secondgreen}{RGB}{226,239,218}
\definecolor{headergray}{RGB}{242,242,242}
\newcommand{\best}[1]{\cellcolor{bestgreen}\textbf{#1}}
\newcommand{\second}[1]{\cellcolor{secondgreen}#1}

\definecolor{cvprblue}{rgb}{0.21,0.49,0.74}
\usepackage[pagebackref,breaklinks,colorlinks,allcolors=cvprblue]{hyperref}

\def\confName{CVPR}
\def\confYear{2027}
\usepackage{cuted}
\usepackage{capt-of}

\makeatletter
\newcommand{\ps@arxivfirstpage}{%
  \ps@plain
  \let\arxiv@plainfoot\@oddfoot
  \def\@oddfoot{%
    \rlap{\normalfont\footnotesize
      \shortstack[l]{%
        \rule{0.4\columnwidth}{0.4pt}\\
        \textsuperscript{*}Both authors contributed equally to this work as co-first authors.\\
        \textsuperscript{\textdagger}Corresponding author.}}%
    \arxiv@plainfoot
  }%
  \let\@evenfoot\@oddfoot
}
\makeatother

\title{Dynamic Airspace: A Benchmark for 4D Semantic \\ Occupancy Generation for UAV}
\author{%
  Wenli Nong\textsuperscript{1,2*}\quad
  Mingkang Zhou\textsuperscript{2*}\quad
  Wenzhuo Zhou\textsuperscript{2}\quad
  Yixin Zhang\textsuperscript{2}\\
  Lei Wang\textsuperscript{3}\quad
  Tianyu Wang\textsuperscript{4}\quad
  Yue Yao\textsuperscript{2\textdagger}\\[0.4em]
  \normalsize\textsuperscript{1}Xi'an Jiaotong University\qquad
  \normalsize\textsuperscript{2}Shandong University\qquad
  \normalsize\textsuperscript{3}Griffith University\qquad
  \normalsize\textsuperscript{4}MBZUAI
}
\vspace{-0.5cm}

\begin{document}
\maketitle
\thispagestyle{arxivfirstpage}

\begin{strip}
    \centering
    \vspace{-1.2cm}
    \includegraphics[width=\textwidth]{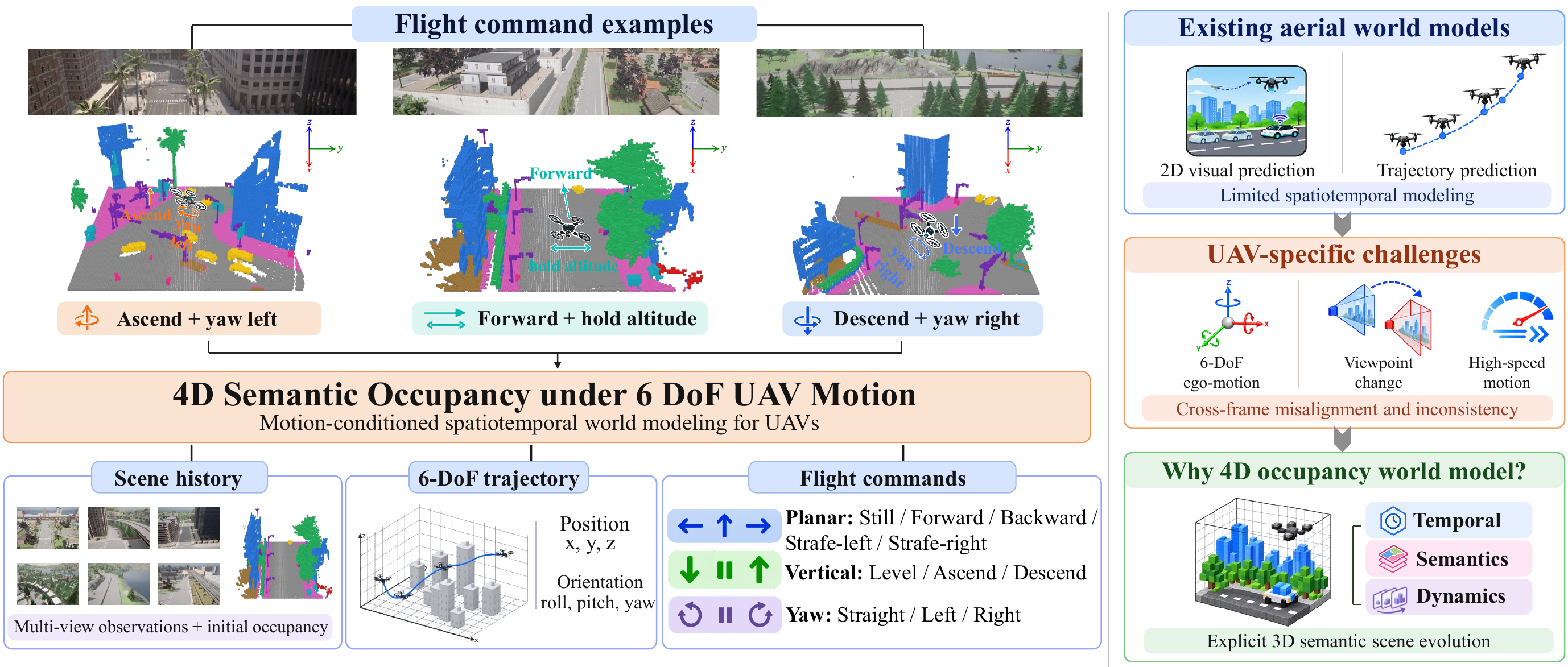}
    \vspace{-0.6cm}
    \captionof{figure}{\textbf{Overview of UAVX.}
    UAVX synchronizes multi-view observations, 6-DoF UAV trajectories,
    and temporally aligned 4D semantic occupancy sequences.
    The limitations of existing aerial world models and challenges
    arising from 6-DoF UAV motion motivate explicit modeling of
    3D geometry, semantics, and temporal dynamics.}
    \label{fig:overview}
\end{strip}

\begin{abstract}
World models are becoming 
important for UAV embodied intelligence, as they enable agents to anticipate future environmental states before taking actions. However, many existing UAV world models still formulate world prediction primarily as 2D video generation, which overlooks the inherently 3D nature of UAV motion. Unlike ground agents, UAVs move freely in 3D space, and their future prediction should therefore capture 3D dynamic airspace, particularly changes in altitude along the vertical axis.
Thus, in this paper, we present UAVX, a platform collecting large-scale data of dynamic 3D airspace for UAV world modeling. Specifically, we formulate future airspace prediction as 4D semantic occupancy generation, where the 3D occupancy and semantic state of the environment are predicted over time.
We simulate UAV motion with 6-DoF control in large-scale 3D environments. As UAVX moves along 6-DoF trajectories, our system continuously records UAV observations together with the corresponding 4D semantic occupancy evolution, forming a large-scale benchmark for learning and evaluating future airspace prediction.
Experimentally, we benchmark six representative methods on UAVX. The results show that existing methods generally struggle with 4D semantic occupancy generation under complex 6-DoF UAV motion, with temporal consistency remaining a major challenge. Even the best-performing method, GenieDrive, achieves only 65.31\% on the temporal consistency metric. Meanwhile, our benchmark shows that methods that explicitly model the temporal evolution of UAV motion tend to achieve better performance, suggesting that motion-aware temporal modeling is a promising direction for future UAV world models.
The project page is available at \url{https://zlsbksdxl.github.io/DynamicAirspace/}.

\end{abstract}
\maketitle

\section{Introduction}

\begin{figure*}[t]
    \centering
    \includegraphics[width=\textwidth]{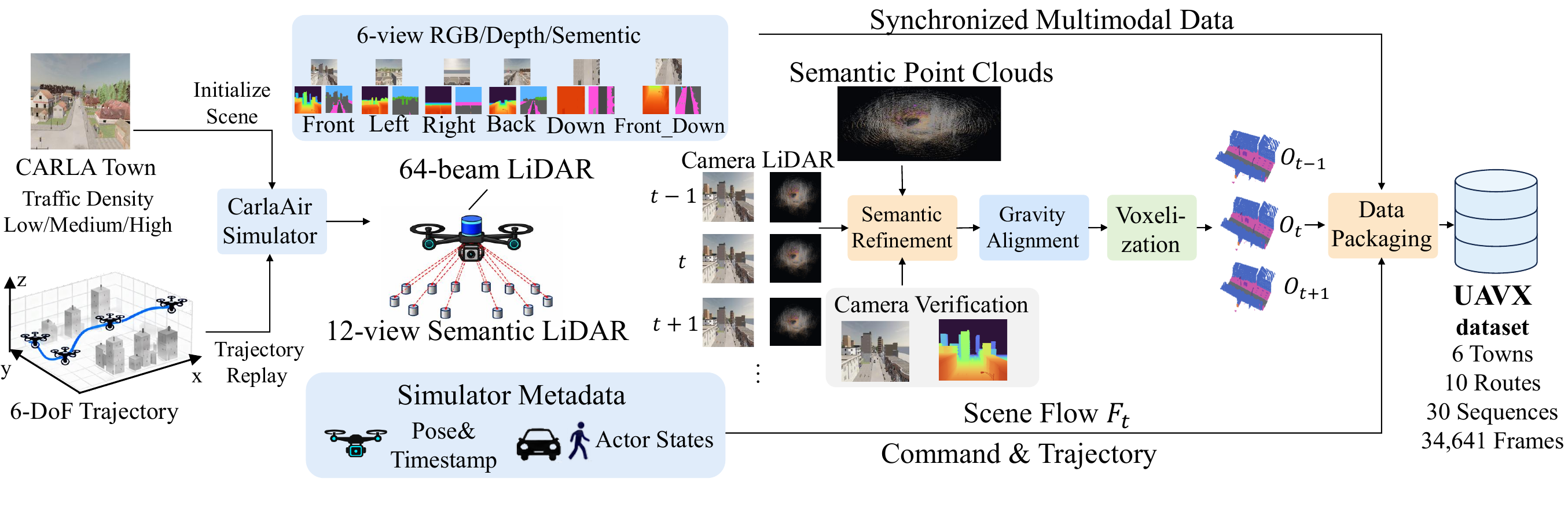}
    \vspace{-0.8cm}
    \caption{\textbf{UAVX platform.}
    Across different towns and traffic densities, the UAV 
    collects multimodal data along 6-DoF trajectories, which are then processed through semantic refinement, gravity alignment, and voxelization to construct 4D semantic occupancy sequences.}
    \label{fig:dataset_pipeline}
    \vspace{-0.3cm}
\end{figure*}

World models capture the evolution of environmental states under agent actions~\citep{ha2018worldmodels}. They enable embodied agents to anticipate future states and support planning and decision-making. Recent advances in generative and temporal modeling have extended world models beyond low-dimensional state prediction. They can now predict visual observations~\citep{bruce2024genie,brooks2024sora} and model structured 3D scenes~\citep{zheng2024occworld,bian2025dynamiccity}. Such capabilities are particularly important for UAV embodied intelligence~\citep{zhao2025airscape,zhang2025anwm}. Unlike ground agents, UAVs operate freely in 3D space and experience continuous changes in position, altitude, orientation, and viewpoint. Effective UAV world models therefore need to reason about free space, static structures, and dynamic actors in the surrounding airspace. Predicting how this 3D airspace evolves is therefore essential for flight planning, simulation, training, and safety analysis.

Scene representation is central to UAV world modeling. A suitable representation should capture not only scene appearance, but also 3D geometry, spatial occupancy, semantic structure, and temporal evolution. Visual prediction describes how future observations may appear, but it does not model the structure of the surrounding 3D space. Trajectory prediction focuses on the motion of the UAV itself and provides limited information about environmental evolution. In contrast, 4D semantic occupancy represents 3D geometry and semantic categories as temporally evolving voxel sequences~\citep{ma2024cam4docc,bian2025dynamiccity}. It describes what occupies the space, where each element is located, and how the scene changes over time~\citep{zheng2024occworld,wang2025uniocc}. This makes 4D semantic occupancy a natural representation for modeling future 3D dynamic airspace.

Learning coherent 4D semantic occupancy for UAVs remains challenging. UAVs can translate along all three spatial axes and rotate in roll, pitch, and yaw\citep{zhao2025airscape}. Such 6-DoF motion leads to rapid viewpoint changes and large spatial variation across observations\citep{zhang2025anwm}. Vertical motion further changes the observed 3D structure, while high-speed flight increases inter-frame variation. Meanwhile, onboard sensors often provide only local and sparse observations\citep{gross2026occufly}. Effective modeling therefore requires temporal alignment of observations while accounting for UAV ego-motion. Models also need to distinguish motion-induced changes from actual changes in the environment\citep{wang2025uniocc}. As shown in Fig.~\ref{fig:overview}, these factors make spatial alignment and temporal consistency difficult. They motivate a dedicated benchmark for learning and evaluating 4D UAV world models.

UAVX provides a platform for 4D UAV world modeling in dynamic 3D airspace. It supports full 6-DoF UAV control in large-scale 3D urban environments. UAVX collects data along continuous flight trajectories with substantial changes in position, altitude, orientation, and viewpoint. Along these trajectories, it synchronously records sensor observations, UAV poses, dynamic actor states, and semantic occupancy. These records are used to construct temporally aligned 4D semantic occupancy sequences. The resulting sequences preserve spatial and temporal continuity along each flight trajectory. They provide a foundation for learning and evaluating future airspace prediction under complex aerial motion.
We 
evaluate six representative methods on UAVX. All methods are evaluated using unified data splits, voxel representations, and evaluation protocols. The results show that accurate and temporally coherent 4D prediction remains difficult under complex 6-DoF motion. The main failure modes include spatial misalignment, incomplete geometry and semantics, and temporal error accumulation. Methods that explicitly model UAV motion and temporal evolution tend to achieve better performance. These findings highlight the importance of motion-aware temporal modeling for future UAV world models.

\section{Related Work}
\label{sec:related_work}

\noindent\textbf{World models} learn predictive representations of environments and model their evolution under different actions~\citep{ha2018world,hafner2019planet,hafner2023mastering}.
Early methods focused on latent dynamics for model-based planning~\citep{hafner2019planet,hafner2019dreamer}, while recent generative models synthesize future visual observations~\citep{brooks2024video,bruce2024genie}.
However, pixel-level prediction does not explicitly preserve 3D geometry, semantic structure, or physical consistency~\citep{xu2024occupancy,kong2025worldmodeling}.
Therefore, structured representations such as occupancy and scene flow have been adopted in embodied world models~\citep{liu2019flownet3d,wei2023surroundocc,huang2023tpvformer}.
Compared with image-space predictions, these representations provide explicit spatial states that can be aligned across time and queried for planning~\citep{ma2024cam4docc,zheng2024occworld}.
They also offer a common interface for jointly modeling scene geometry, semantic information, and object motion under action-conditioned prediction~\citep{zheng2024occworld,kong2025worldmodeling}.
Recent studies have further extended world modeling from visual prediction to structured 3D and 4D scene generation, establishing a connection between predictive modeling and temporally evolving spatial representations~\citep{kong2025worldmodeling,wang2024occsora,bian2025dynamiccity}.

\noindent\textbf{4D occupancy generation} aims to synthesize 3D geometry, semantic labels, and temporal evolution as temporally aligned semantic occupancy sequences~\citep{kong2025worldmodeling}.
Early occupancy methods mainly focused on single-frame 3D semantic reconstruction from multi-view images or depth observations, using voxel-based and tri-perspective representations to preserve geometric and semantic information~\citep{song2017semantic,cao2022monoscene,huang2023tpvformer,wei2023surroundocc}.
Recent approaches extend this setting to future occupancy prediction and long sequence generation. 
Cam4DOcc formulates future occupancy prediction as a camera-based forecasting problem, while OccWorld predicts future occupancy states directly in occupancy space~\citep{ma2024cam4docc,zheng2024occworld}. 
OccSora further investigates long-sequence 4D semantic occupancy generation with generative modeling, and DynamicCity learns compact latent representations for synthesizing temporally evolving occupancy sequences~\citep{wang2024occsora,bian2025dynamiccity}. 
UniOcc provides a unified framework and evaluation protocol for occupancy prediction and forecasting across different settings~\citep{wang2025uniocc}.
However, under complex 6-DoF UAV motion, existing methods 
struggle to generate accurate and temporally coherent 4D semantic occupancy sequences, highlighting the importance of explicitly modeling UAV motion and its temporal evolution.

\begin{figure*}[t]
    \centering
    \includegraphics[width=0.8\textwidth]{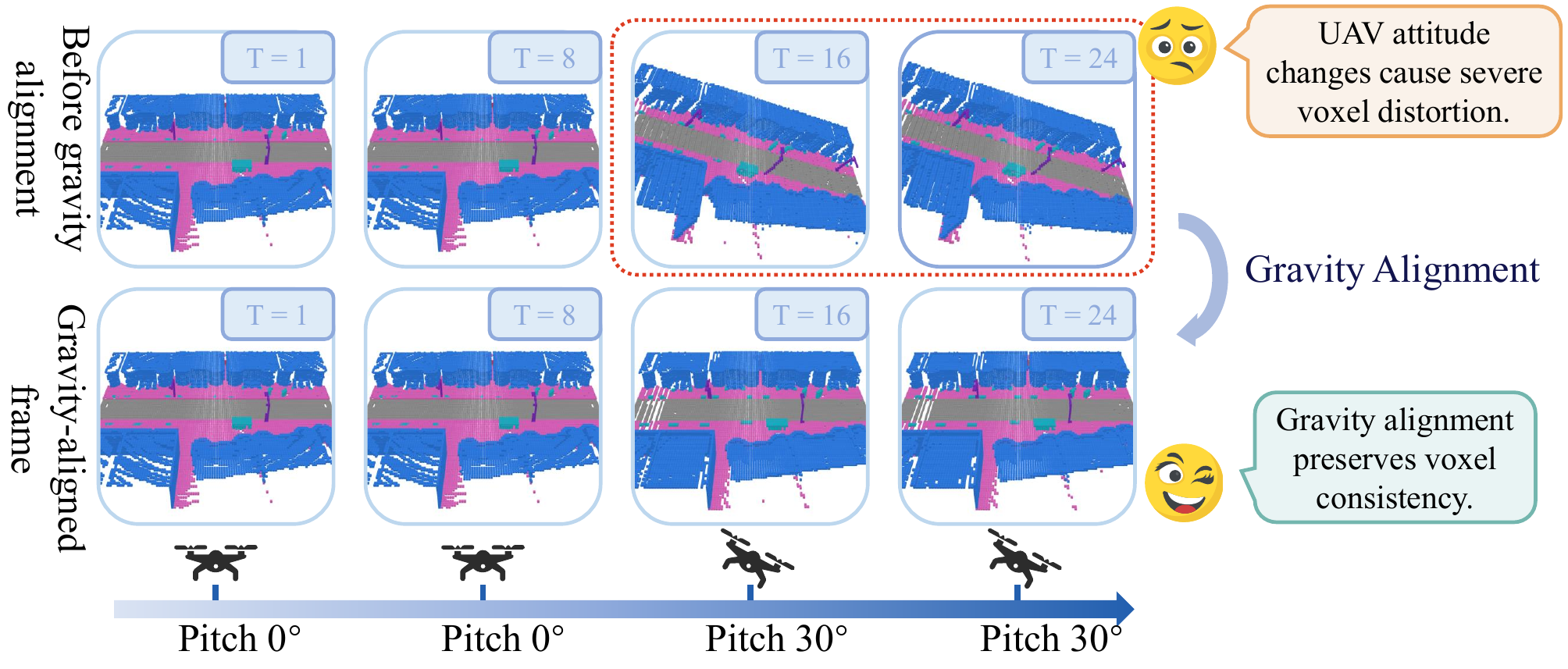}
    \vspace{-0.2cm}
    \caption{\textbf{Effect of gravity alignment.}
    UAV attitude changes, especially variations in pitch and roll,
    can cause severe distortion in UAV-centered voxel representations.
    Gravity alignment removes these attitude variations while preserving UAV position and heading, resulting in more consistent voxel structures across time.}
    \label{fig:gravity_alignment}
    \vspace{-0.3cm}
\end{figure*}

\section{The UAVX Platform}

UAVX is a data collection platform for future airspace prediction under continuous 6-DoF UAV motion.We implement UAVX in CARLA-Air~\citep{zeng2026carlaair} and replay UAV trajectories in large-scale 3D environments while synchronously collecting sensor observations, UAV poses, and scene states. As illustrated in Fig.~\ref{fig:dataset_pipeline}, we further construct temporally aligned 4D semantic occupancy sequences together with the corresponding UAV trajectories and flight commands, providing the data required for learning and evaluating future airspace prediction.

\noindent\textbf{Problem setup.}
UAV world modeling requires a representation of 3D space and its temporal evolution. 
UAVs can move freely with 6-DoF motion, including translation along three spatial axes and rotation in roll, pitch, and yaw, exposing them to different spatial structures and viewpoints.
Vehicles, pedestrians, and other dynamic actors continuously change the surrounding environment. Future airspace prediction should 
capture both 3D spatial occupancy and its evolution over time.
We formulate future airspace prediction as 4D semantic occupancy generation. 
A sequence of length $T$ is represented as
$\mathcal{O}_{1:T}\!\!=\!\!\{\mathcal{O}_t\}_{t\!=\!1}^{T}$,
where $\mathcal{O}_t$ denotes 
semantic occupancy state at time 
$t$. 
This representation 
describes 3D geometry, semantic categories, and temporal evolution. In UAVX, each occupancy frame is associated with the corresponding UAV pose, allowing scene evolution to be modeled under continuous aerial motion.

\subsection{6-DoF Simulation}

CARLA-Air~\citep{zeng2026carlaair} provides a unified simulation environment that combines large-scale CARLA urban scenes and dynamic traffic with multirotor UAV simulation. Building on this environment, UAVX replays UAV trajectories and synchronously records the data required for future airspace prediction. At time step $t$, the UAV state is represented as 
$\boldsymbol{\xi}_t=(x_t,y_t,z_t,\phi_t,\theta_t,\psi_t)$, where $(x_t,y_t,z_t)$ denotes position, and $\phi_t$, $\theta_t$, and $\psi_t$ denote roll, pitch, and yaw, respectively. The corresponding rigid-body pose is
\begin{equation}
\mathbf{P}_t=
\begin{bmatrix} 
\mathbf{R}_t & \mathbf{t}_t \\ 
\mathbf{0}^{\top} & 1 
\end{bmatrix}
\in SE(3),
\end{equation}
where $\mathbf{t}_t\!=\!(x_t,y_t,z_t)^\top$ is the UAV translation and $\mathbf{R}_t\!\in\! SO(3)$ describes its orientation. Under the ZYX Euler-angle convention, $\mathbf{R}_t\!=\!\mathbf{R}_z(\psi_t)\mathbf{R}_y(\theta_t)\mathbf{R}_x(\phi_t)$, where $\mathbf{R}_x$, $\mathbf{R}_y$, and $\mathbf{R}_z$ are rotations around the corresponding axes.
%
A trajectory of length $T$ is represented by $\tau_{1:T}\!=\!\{\boldsymbol{\xi}_t\}_{t=1}^{T}$. Using the first frame as 
reference, the relative UAV pose is
\begin{equation}
\Delta\mathbf{P}_{1\rightarrow t}=\mathbf{P}_1^{-1}\mathbf{P}_t.
\end{equation}
Here, $\Delta\mathbf{P}_{1\rightarrow t}$ represents the UAV ego-motion from the first frame to time $t$, including both translation and rotation. The resulting relative pose sequence provides a consistent geometric description of UAV motion across the trajectory, which is used to relate observations across time.

UAVX includes multiple UAV trajectories across different towns. To further diversify the dynamic environment, each trajectory is replayed under low, medium, and high traffic densities, while the UAV trajectory itself is kept unchanged. During replay, UAVX synchronously records six-view RGB, depth, and semantic images, an onboard LiDAR scan, and the UAV pose at each time step. We also record the poses, velocities, and 3D bounding boxes of surrounding vehicles and pedestrians to describe their temporal evolution. In addition, twelve semantic LiDARs are used to provide dense observations for constructing the corresponding semantic occupancy. All data at each time step are aligned to the same CARLA frame.

\begin{figure*}[t]
    \centering
    \includegraphics[width=\textwidth]{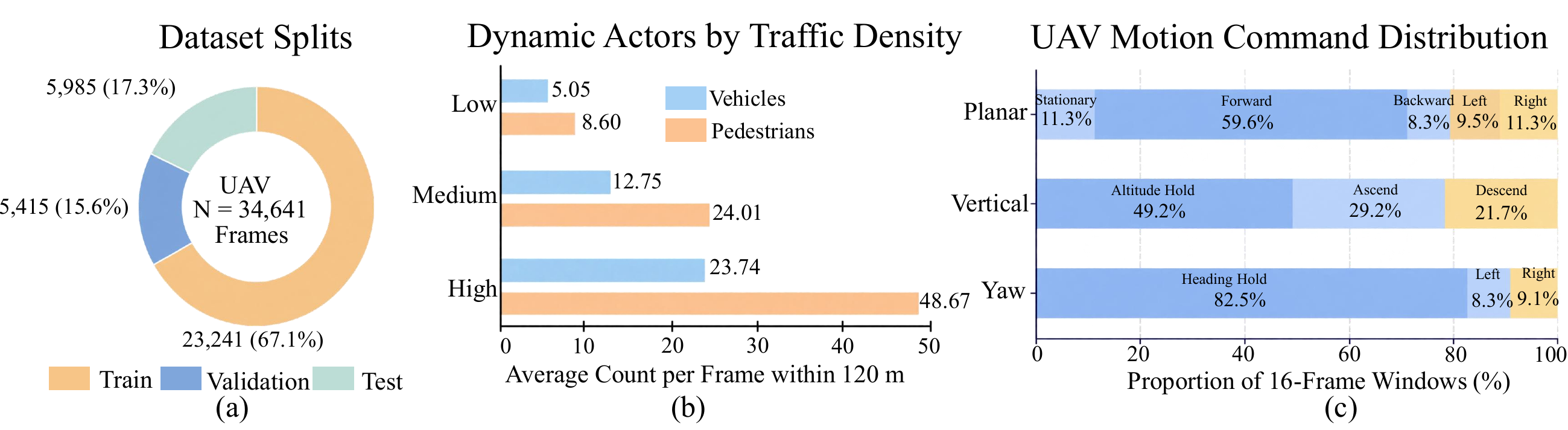}
    \vspace{-0.7cm}
    \caption{\textbf{Dataset Statistics of UAVX.}
    (a) Frame distribution across the town-disjoint training, validation, and test sets.
    (b) Frame-averaged numbers of vehicles and pedestrians within $120\,\mathrm{m}$ of the UAV across all 30 route--density sequences, grouped by traffic density.
    (c) Distributions of planar, vertical, and yaw commands over 11,397 unique 16-frame trajectory windows.}
    \label{fig:dataset_statistics}
    \vspace{-0.2cm}
\end{figure*}

\subsection{4D Occupancy Construction}

As shown in Fig.~\ref{fig:dataset_pipeline}, UAVX constructs 4D semantic occupancy sequences from synchronized observations and scene states. At each time step, point clouds from different viewpoints are transformed into a common reference frame and fused. Synchronized semantic images and depth maps are then used to refine unreliable semantic labels. A label is updated only when its projection and depth are consistent with the observations and no semantic conflict occurs across views. This process preserves the spatial locations of existing points.
Before voxelization, we apply gravity alignment to handle UAV attitude changes. 
Let $\mathbf{q}$ be a 3D point in the world coordinate system. 
Its coordinates in the gravity-aligned frame at time $t$ are
\begin{equation}
\mathbf{q}_t^{g}
=
\mathbf{R}_z(\psi_t)^\top
\left(\mathbf{q}-\mathbf{t}_t\right),
\end{equation}
where $\mathbf{q}_t^{g}$ denotes the point in the gravity-aligned frame. This frame follows the UAV position and heading but does not inherit its roll and pitch. As shown in Fig.~\ref{fig:gravity_alignment}, gravity alignment reduces voxel distortion caused by UAV attitude changes and preserves spatial consistency across time. The aligned points are then discretized into a UAV-centered semantic voxel grid, where LiDAR ray tracing is used to estimate free space and regions without observational support remain invalid.
Multi-frame static information further supplements sparsely observed structures, while synchronized actor states provide correspondences for moving objects and scene flow. The occupancy grids, validity masks, relative poses, and scene flow are then organized into temporally aligned 4D semantic occupancy sequences. Each sequence is associated with the corresponding UAV trajectory and flight commands.
Based on this construction pipeline, UAVX contains 34,641 synchronized frames across different towns, flight routes, and traffic conditions. Fig.~\ref{fig:dataset_statistics} summarizes the dataset statistics, including dynamic actor distributions and UAV motion commands. 

\begin{table*}[t]
\centering
\scriptsize
\caption{\textbf{Summary of representative methods on the UAVX benchmark.} Results
are grouped by reconstruction, generation, and conditional control, covering
semantic fidelity, distributional quality, temporal consistency, and adherence
to commands and trajectories.}
\vspace{-0.3cm}
\label{tab:benchmark_summary}
\setlength{\tabcolsep}{2.4pt}
\resizebox{\linewidth}{!}{\begin{tabular}
{@{\extracolsep{\fill}}llcccccccccc@{}}
\toprule
\multirow{2}{*}[-7pt]{\textbf{Method}} & \multirow{2}{*}[-7pt]{\textbf{Venue}}
& \multicolumn{1}{c}{\textbf{Recon.}}
& \multicolumn{5}{c}{\textbf{Generation}}
& \multicolumn{4}{c}{\textbf{Conditional control}} \\
\cmidrule(lr){3-3}\cmidrule(lr){4-8}\cmidrule(l){9-12}
& &
\shortstack{\textbf{mIoU}\\\textbf{\boldmath (\%) $\uparrow$}}
& \shortstack{\textbf{mIoU}\\\textbf{\boldmath (\%) $\uparrow$}}
& \shortstack{\textbf{\boldmath FID$_{3D}$}\\\textbf{\boldmath $\downarrow$}}
& \shortstack{\textbf{\boldmath KID$_{3D}$}\\\textbf{\boldmath $\downarrow$}}
& \shortstack{\textbf{BG-Cons.}\\\textbf{\boldmath (\%) $\uparrow$}}
& \shortstack{\textbf{FGSC}\\\textbf{\boldmath (\%) $\uparrow$}}
& \shortstack{\textbf{Mean axis}\\\textbf{\boldmath (\%) $\uparrow$}}
& \shortstack{\textbf{Joint}\\\textbf{\boldmath (\%) $\uparrow$}}
& \shortstack{\textbf{ADE (m)}\\\textbf{\boldmath $\downarrow$}}
& \shortstack{\textbf{FDE (m)}\\\textbf{\boldmath $\downarrow$}} \\
\midrule
OccSora~\citep{wang2024occsora} & arXiv '24
& 8.59 & 0.58 & 31.625 & 0.679 & 28.30 & 46.08 & 46.39 & 21.58 & 2.618 & 5.216 \\
OccWorld~\citep{zheng2024occworld} & ECCV '24
& 35.61 & \second{18.35} & \second{2.476} & \best{0.019} & \second{52.07} & 48.13 & \second{65.61} & \second{57.64} & \best{1.527} & \best{3.095} \\
SemCity~\citep{lee2024semcity} & CVPR '24
& \second{66.55} & 0.56 & 12.142 & 0.165 & 0.50 & 15.32 & 30.53 & 1.72 & 3.681 & 6.396 \\
DynamicCity~\citep{bian2025dynamiccity} & ICLR '25
& 56.82 & 17.42 & \best{1.587} & \best{0.019} & 40.66 & \second{52.49} & 60.22 & 39.27 & 1.960 & 3.886 \\
UniScene~\citep{li2025uniscene} & CVPR '25
& 53.66 & 8.73 & 11.720 & 0.275 & 43.78 & 44.24 & 58.92 & 40.27 & \second{1.665} & \second{3.232} \\
GenieDrive~\citep{yang2026geniedrive} & CVPR '26
& \best{67.02} & \best{38.20} & 2.499 & \second{0.034} & \best{61.59} & \best{69.03} & \best{73.14} & \best{64.76} & 1.834 & 3.807 \\
\bottomrule
\end{tabular}}
\end{table*}

\begin{figure*}[tbp]
\centering
\includegraphics[width=\textwidth]{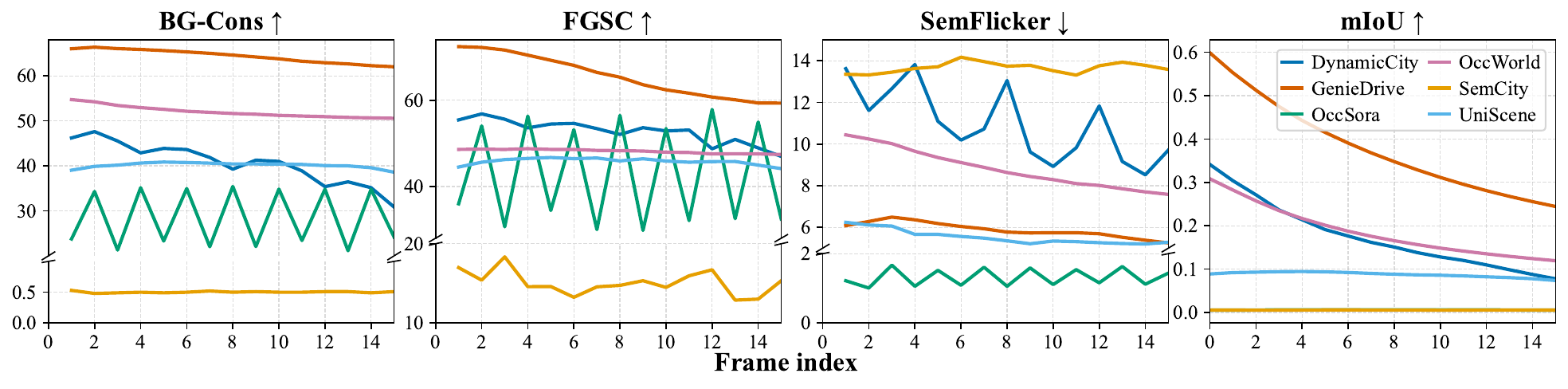}
\vspace{-0.4cm}
\setlength{\abovecaptionskip}{0pt}
\caption{\textbf{Frame-wise temporal consistency and semantic fidelity on the
UAVX test set.} From left to right, the four panels show BG-Cons., FGSC,
SemFlicker, and semantic mIoU across the 16-frame horizon. BG-Cons. and FGSC measure static
background and dynamic-object shape stability after motion compensation,
whereas SemFlicker measures semantic label changes in stable regions.}
\label{fig:temporal_consistency}
\vspace{-0.2cm}
\end{figure*}

\begin{table*}[t]
\centering
\caption{\textbf{Reconstruction performance on the UAVX test set.} We compare
semantic overlap, geometric fidelity, change localization, and temporal
consistency in reconstructed occupancy.}
\vspace{-0.3cm}
\label{tab:reconstruction_results}
\resizebox{\linewidth}{!}{%
\begin{tabular}{lccccccc}
\toprule
\textbf{Method} & \textbf{\boldmath mIoU (\%) $\uparrow$} & \textbf{\boldmath bIoU (\%) $\uparrow$} & \textbf{\boldmath $F@1v$ $\uparrow$} & \textbf{\boldmath ChgIoU $\uparrow$} & \textbf{\boldmath BG-Cons. $\uparrow$} & \textbf{\boldmath FGSC $\uparrow$} & \textbf{\boldmath SemFlicker $\downarrow$} \\
\midrule
OccSora~\citep{wang2024occsora} & 8.59 & 22.94 & 19.70 & 2.83 & 34.30 & 45.98 & 8.38 \\
OccWorld~\citep{zheng2024occworld} & 35.61 & 53.29 & 59.62 & 15.03 & 54.24 & 52.77 & 8.43 \\
SemCity~\citep{lee2024semcity} & \second{66.55} & 51.05 & 66.16 & \second{26.80} & \second{61.11} & 64.50 & \best{4.20} \\
DynamicCity~\citep{bian2025dynamiccity} & 56.82 & \second{64.93} & \second{78.30} & 18.11 & \best{61.65} & \second{66.18} & 7.14 \\
UniScene~\citep{li2025uniscene} & 53.66 & 62.63 & 75.64 & 21.94 & 54.47 & 61.94 & 7.96 \\
GenieDrive~\citep{yang2026geniedrive} & \best{67.02} & \best{73.10} & \best{85.65} & \best{29.75} & 56.28 & \best{67.18} & \second{6.63} \\
\bottomrule
\end{tabular}%
}
\vspace{-0.2cm}
\end{table*}

\begin{table*}[t]
\centering
\caption{\textbf{Generation performance on the UAVX test set.} We compare semantic
fidelity and temporal consistency under each method's conditioning setting. SemCity lacks temporal
modeling and consequently performs poorly on this task.}
\vspace{-0.3cm}
\label{tab:generation_paired}
\resizebox{\linewidth}{!}{%
\begin{tabular}{llccccc}
\toprule
\multirow{2}{*}[-2pt]{\textbf{Method}} & \multirow{2}{*}[-2pt]{\textbf{Condition}} & \multicolumn{2}{c}{\textbf{Semantic fidelity}}
& \multicolumn{3}{c}{\textbf{Temporal consistency}} \\
\cmidrule(lr){3-4}\cmidrule(l){5-7}
& & \textbf{\boldmath mIoU (\%) $\uparrow$} & \textbf{\boldmath bIoU (\%) $\uparrow$} & \textbf{\boldmath BG-Cons. $\uparrow$}
& \textbf{\boldmath FGSC $\uparrow$} & \textbf{\boldmath SemFlicker $\downarrow$} \\
\midrule
OccSora~\citep{wang2024occsora} & Trajectory
& 0.58 & 2.88 & 28.30 & 46.08 & \best{1.32} \\
OccWorld~\citep{zheng2024occworld} & History
& \second{18.35} & \second{36.04} & \second{52.07} & 48.13 & 8.82 \\
SemCity~\citep{lee2024semcity} & Single-frame
& 0.56 & 4.40 & 0.50 & 15.32 & 13.67 \\
DynamicCity~\citep{bian2025dynamiccity} & History + trajectory
& 17.42 & 29.47 & 40.66 & \second{52.49} & 10.96 \\
UniScene~\citep{li2025uniscene} & BEV layout
& 8.73 & 12.77 & 43.78 & 44.24 & \second{5.06} \\
GenieDrive~\citep{yang2026geniedrive} & Current occupancy + control
& \best{38.20} & \best{52.98} & \best{61.59} & \best{69.03} & 5.88 \\
\bottomrule
\end{tabular}%
}
\vspace{-0.3cm}
\end{table*}

\section{Evaluation Protocol}
\label{sec:evaluation}

To comprehensively evaluate 4D semantic occupancy models for UAV world modeling,
we organize the evaluation into four complementary dimensions: Reconstruction
Metrics measure the preservation of spatial geometry and semantic categories;
Temporal Consistency Metrics assess scene stability under full 6-DoF UAV
ego-motion and legitimate object motion; Generation Distribution Quality Metrics
evaluate the realism, similarity, coverage, and diversity of generated
occupancy distributions; and Conditional Generation and Control Metrics measure
trajectory following, command following, and physical validity.
All evaluations follow a unified protocol with the same semantic taxonomy,
voxel grid, clip definition, and data split.

\subsection{Reconstruction Metrics}

Two complementary reconstruction metrics 
are used. 
Surface $F@1v$ measures boundary displacement and thin-structure loss at the physical voxel resolution, whereas Change IoU measures if 
the model preserves actual occupancy changes after compensating for UAV ego-motion.

\noindent\textbf{Surface $\mathbf{F@1v}$.}
For each frame, let $P_t$ and $G_t$ denote the predicted and ground-truth
occupied/free interface point sets. With
$d(p,G_t)=\min_{g\in G_t}\|p-g\|_2$ and
$\tau=\max(v_x,v_y,v_z)$, the one-voxel surface score is the mean frame-level
harmonic mean of the directed surface precision $P_t^{1v}$ and recall
$R_t^{1v}$ 
(detailed definitions are 
in
Appendix~\ref{app:metric_derivations}):
\begin{equation}
F@1v=\frac1{N_{\rm frames}}\sum_t
\frac{2P_t^{1v}R_t^{1v}}{P_t^{1v}+R_t^{1v}}.
\label{eq:surface_fscore}
\end{equation}

\noindent\textbf{Change-region IoU.}
Let $W_t$ warp frame $t+1$ into frame $t$ using the frozen relative
$\mathrm{SE}(3)$ pose, and define the ground-truth and predicted change masks
by $\Delta_t(Y)=\mathbf 1[Y_t\ne W_t(Y_{t+1})]$. The change-region score is
\begin{equation}
\mathrm{ChgIoU}_t=\mathrm{IoU}\bigl(\Delta_t(\hat Y),\Delta_t(Y)\bigr),
\label{eq:change_iou}
\end{equation}
computed over the 15 adjacent pairs of a 16-frame clip and restricted to their common valid region. The detailed derivations, masking rules, and aggregation procedures are provided in the Appendix.

\subsection{Temporal Consistency Metrics}

This subsection focuses on three complementary temporal metrics. BG-Cons.
measures the stability of static background classes after full 6-DoF ego-motion
compensation. FGSC measures whether moving objects preserve their shape after
translation and rotation are removed. SemFlicker measures semantic changes in
regions that should remain stable. Following UniOcc~\citep{wang2025uniocc}, all
three metrics use the UAVX taxonomy and full relative $\mathrm{SE}(3)$
alignment. 

\noindent\textbf{BG-Cons.}
Let $\Omega_t$ be the common valid region after warping, $S$ the frozen set of
static classes, and $B_t^s$ the voxel mask for 
class $s$. 
The class-aware
background consistency is
\begin{equation}
\begin{aligned}
\mathrm{BG\mbox{-}Cons.}&=\frac1{T-1}\sum_{t=1}^{T-1}\frac1{|S|}\sum_{s\in S}\\
&\quad\times
\mathrm{IoU}_{\Omega_t}\!\left(B_t^s,
\mathrm{Warp}(B_{t+1}^s,T_{t\leftarrow t+1})\right).
\end{aligned}
\label{eq:bg_consistency}
\end{equation}

\noindent\textbf{FGSC.}
For dynamic objects, direct overlap would incorrectly penalize legitimate
motion. Let $I_t^k$ be the voxel mask of dynamic instance $k$ and $K_t$ the set
of instances associated across frames $t$ and $t+1$. After removing translation
and rotation, the foreground shape consistency is
\begin{equation}
\!\!\!\!\!\!\mathrm{FGSC}\!=\!\frac1{T-1}\!\sum_{t=1}^{T-1}\frac1{|K_t|}\!\sum_{k\in K_t}
\mathrm{IoU}\!\left(I_t^k,\mathrm{Align}(I_{t+1}^k)\right),
\label{eq:fg_consistency}
\end{equation}
which measures shape preservation. 

\noindent\textbf{SemFlicker.}
Define the stable region as
$\mathrm{Stable}_t=\Omega_t\cap\{Y_t=W_t(Y_{t+1})\}\cap\mathrm{StaticRegion}_t$.
The semantic flicker score is
\begin{equation}
\begin{aligned}
\mathrm{SemFlicker}&=\frac1{T-1}\sum_{t=1}^{T-1}\\
&\quad\times
\frac{\sum_{v\in\mathrm{Stable}_t}\mathbf1[\hat Y_t(v)\ne
\mathrm{Warp}(\hat Y_{t+1})(v)]}{|\mathrm{Stable}_t|}.
\end{aligned}
\label{eq:semantic_flicker}
\end{equation}
The 
derivations of the motion transform, class macro-averaging,
instance association, stable-region construction, and edge-case handling are
provided in the Appendix.

\subsection{Generation Distribution Quality Metrics}

Following DynamicCity~\citep{bian2025dynamiccity}, we use FID, KID, Precision, Recall, and Inception Score (IS) for both 2D and 3D evaluation to assess the realism, distributional similarity, coverage, and diversity of generated occupancy clips. For 2D evaluation, we first render 3D occupancy clips into 2D images and then compute the metrics using image features. InceptionV3~\citep{szegedy2016inception} is used to compute IS and extract 2048-dimensional features for FID and KID, while VGG-16~\citep{simonyan2015vgg} provides 512-dimensional features for Precision and Recall. For 3D evaluation, we apply global average pooling to the output of the final downsampling block of a semantic MinkowskiUNet to obtain 256-dimensional features for FID, KID, Precision, and Recall. We also use this network to compute IS. Because covariance estimates for Precision and Recall are unstable in high dimensions with limited samples, we apply PCA only to those metrics, retaining 16 dimensions for 2D and 10 for 3D. Metric definitions and computation details are provided in the Appendix. 

\begin{figure}[t]
    
    \centering
    \includegraphics[width=\linewidth]{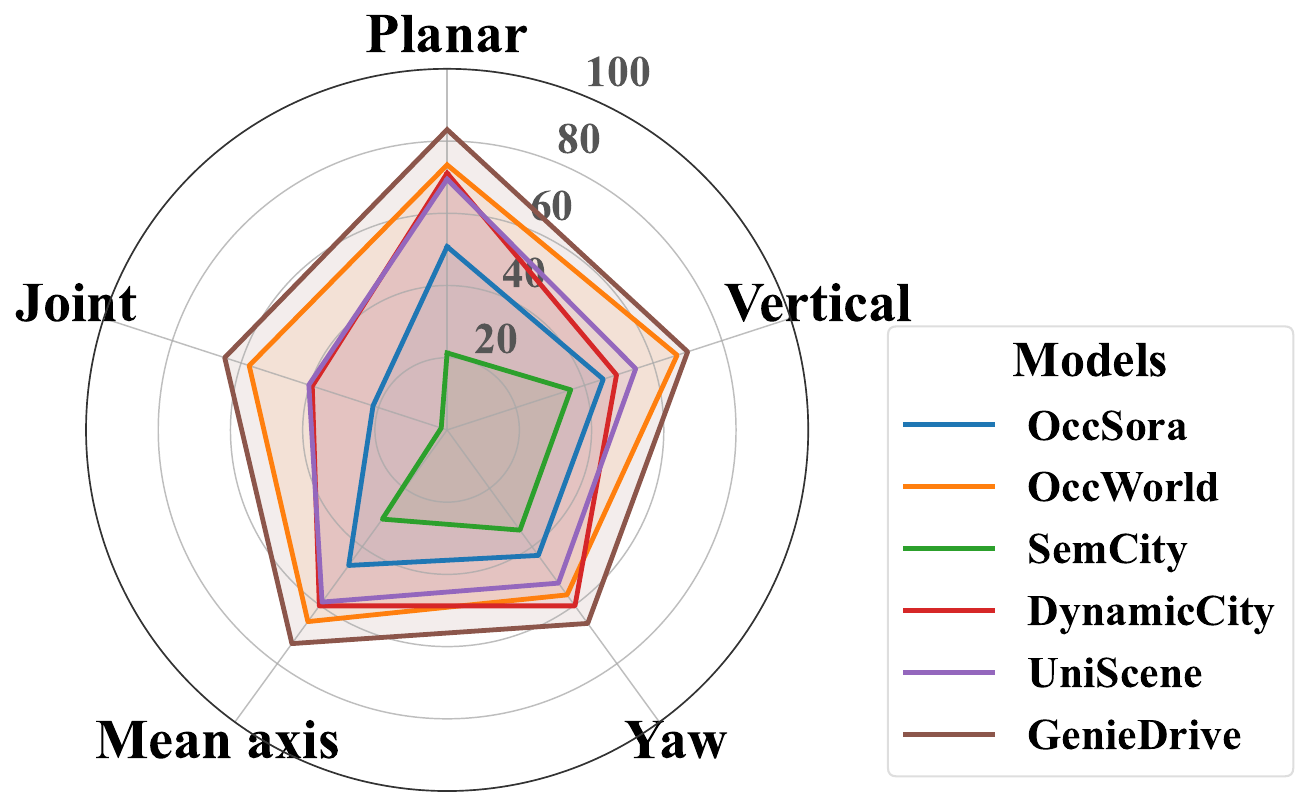}
    \vspace{-0.5cm}
    \captionsetup{font=small, skip=2pt}
    \caption{\textbf{
    Recognition accuracy (\%).
    } 
    Higher values indicate more reliable recognition across control dimensions.
    }
    \label{fig:command_accuracy_radar}
    \vspace{-0.5cm}
\end{figure}

\begin{table*}[t]
\centering
\caption{\textbf{Distributional quality of 4D occupancy generation 
.} 
We report 2D and 3D IS, FID, KID, and distribution precision and
recall to assess realism, distributional similarity, and coverage.}
\vspace{-0.3cm}
\label{tab:generation_raw}
\resizebox{\linewidth}{!}{%
\begin{tabular}{lrrrrrrrrrr}
\toprule
\textbf{Method} & \textbf{\boldmath IS$_{2D}$ $\uparrow$} & \textbf{\boldmath FID$_{2D}$ $\downarrow$} & \textbf{\boldmath KID$_{2D}$ $\downarrow$}
& \textbf{\boldmath P$_{2D}$ $\uparrow$} & \textbf{\boldmath R$_{2D}$ $\uparrow$} & \textbf{\boldmath IS$_{3D}$ $\uparrow$}
& \textbf{\boldmath FID$_{3D}$ $\downarrow$} & \textbf{\boldmath KID$_{3D}$ $\downarrow$} & \textbf{\boldmath P$_{3D}$ $\uparrow$} & \textbf{\boldmath R$_{3D}$ $\uparrow$} \\
\midrule
OccSora~\citep{wang2024occsora} & 1.008 & 616.812 & 4.609 & 0.222 & 0.000 & \best{2.635} & 31.625 & 0.679 & 0.107 & 0.225 \\
OccWorld~\citep{zheng2024occworld} & \second{1.010} & 48.829 & 0.162 & 0.943 & 0.060 & 1.256 & \second{2.476} & \best{0.019} & \second{0.887} & 0.440 \\
SemCity~\citep{lee2024semcity} & \best{1.014} & \second{25.253} & \best{0.059} & 0.719 & \second{0.169} & 1.322 & 12.142 & 0.165 & 0.391 & 0.546 \\
DynamicCity~\citep{bian2025dynamiccity} & 1.007 & \best{16.885} & \second{0.062} & \best{0.991} & 0.068 & 1.129 & \best{1.587} & \best{0.019} & \best{0.907} & \second{0.586} \\
UniScene~\citep{li2025uniscene} & 1.007 & 304.984 & 1.827 & 0.752 & 0.000 & \second{1.727} & 11.720 & 0.275 & 0.361 & 0.113 \\
GenieDrive~\citep{yang2026geniedrive} & \second{1.010} & 31.520 & 0.107 & \second{0.964} & \best{0.422} & 1.201 & 2.499 & \second{0.034} & 0.868 & \best{0.601} \\
\bottomrule
\end{tabular}%
}
\vspace{-0.3cm}
\end{table*}
\subsection{Conditional Generation and Control Metrics}

\noindent\textbf{Trajectory conditioning.}
We evaluate trajectory-conditioned generation in 3D space using position, translational velocity, and yaw errors. Position ADE and FDE quantify average and final 3D displacement drift, respectively; velocity MAE measures errors in the three translational velocity components; and wrapped Yaw MAE measures the shortest angular discrepancy. Lower values indicate more accurate trajectory following.

\noindent\textbf{Command conditioning.} We evaluate command-conditioned generation by testing whether generated
occupancy follows the requested planar, vertical, and yaw commands. A frozen
three-head recognizer computes per-command accuracy, macro accuracy for each
axis, and Joint exact match, where all three axis labels must be correct for the
same clip. Per-command results are macro-averaged; the raw axis and Joint accuracies
are then chance-normalized
using rates $1/5$, $1/3$, $1/3$, and $1/45$, respectively, and the mean
normalized axis score is weighted equally with the normalized Joint score. The
recognizer is trained only on ground-truth training clips, while collision,
out-of-bounds, kinematic-violation, and instance-interpenetration rates are
reported separately as physical-validity diagnostics. The exact normalization,
aggregation, and edge-case handling are detailed in the Appendix. 

\section{Experiments}
\label{sec:experiments}


We evaluate six representative methods using data collected
with the UAVX platform. The evaluation covers occupancy reconstruction,
occupancy generation, and conditional control.
Using the quantitative results in Table~\ref{tab:benchmark_summary},
we analyze reconstruction fidelity, generation quality, temporal consistency,
and adherence to specified trajectories and motion commands.
Qualitative comparisons further examine how well scene structure and
foreground details are preserved over the generation horizon.
Additional experimental results, including comparisons of reconstruction
and generation efficiency, are provided in the Appendix. 

\subsection{Experimental Setup}
\label{sec:experimental_setup}

\noindent\textbf{Benchmark and Dataset.} We collect 34,641 synchronized frames with the UAVX platform across six towns,
ten flight routes, and three traffic densities (low, medium, and high), and
partition them into town-disjoint training (23,241 frames), validation (5,985
frames), and test (5,415 frames) splits. Through the platform's gravity-aligned
voxelization pipeline, continuous 6-DoF flight streams are packaged into
16-frame clips at $10\text{ Hz}$ ($1.5\text{ s}$ horizon, yielding 5,940 test
clips) on a $128\times128\times64$ grid covering
$[-25.6, 25.6]\text{ m}$ horizontally and $[-30.0, 10.0]\text{ m}$ vertically
($[0.4, 0.4, 0.625]\text{ m}$ resolution) under a unified 12-class semantic
taxonomy. Full coordinate conventions and clip specifications are provided in
the Appendix. 

\noindent\textbf{Baselines and Conditioning Setup.} We evaluate six representative methods: static triplane diffusion
(SemCity~\citep{lee2024semcity}, serving as a
single-frame reference), autoregressive forecasting
(OccWorld~\citep{zheng2024occworld} and
GenieDrive~\citep{yang2026geniedrive}), and 4D conditional diffusion
(OccSora~\citep{wang2024occsora}, DynamicCity~\citep{bian2025dynamiccity},
and UniScene~\citep{li2025uniscene}). All models are trained from scratch on
the training split of the collected dataset using NVIDIA GeForce RTX 4090
GPUs. For occupancy reconstruction, we evaluate each method's tokenizer or
autoencoder. For future generation and conditional control, different methods
rely on different conditioning inputs, such as past occupancy, flight
trajectories, or control commands. We therefore retain each method's original
conditioning setup to evaluate its conditional generation capability.

\subsection{Quantitative Results}
\label{sec:quantitative_results}

\noindent\textbf{
Reconstruction.}
The UAV occupancy reconstruction results show that frame-wise methods can achieve high
spatial reconstruction accuracy. As shown in Table~\ref{tab:reconstruction_results},
GenieDrive~\citep{yang2026geniedrive} and SemCity~\citep{lee2024semcity}
independently encode each frame and achieve the two highest semantic mIoU
scores. DynamicCity~\citep{bian2025dynamiccity} jointly compresses clips
into spatial and temporal planes, obtaining lower semantic mIoU than these
two methods but the highest background consistency. This contrast suggests
that voxel-level semantic recovery and cross-frame structure preservation may
favor different representation designs. Specifically, these frame-wise
encoders better preserve spatial information, whereas joint temporal
compression better maintains temporal consistency in downstream generation and
reduces the number of latent elements to predict. 
A promising direction is
to preserve spatial geometry and motion information within a compact
temporal representation, with the aim of improving both generation efficiency
and temporal consistency.

\noindent\textbf{
Generation.} The main difficulty in UAV occupancy generation is maintaining accurate and
temporally consistent scene evolution as the prediction horizon increases.
As shown in Fig.~\ref{fig:temporal_consistency}, frame-wise semantic
accuracy declines markedly for OccWorld~\citep{zheng2024occworld},
DynamicCity~\citep{bian2025dynamiccity}, and
GenieDrive~\citep{yang2026geniedrive}, while background and foreground
consistency also decline or fluctuate. Table~\ref{tab:generation_paired}
shows that, under their native conditioning settings, history-conditioned
OccWorld~\citep{zheng2024occworld} and DynamicCity~\citep{bian2025dynamiccity}, along with current-occupancy-conditioned GenieDrive~\citep{yang2026geniedrive},
outperform the remaining references in overall semantic accuracy and
foreground shape consistency. This suggests the value of observed 3D scene
context, but these overall advantages do not translate into stable prediction
throughout the sequence. The distributional results in
Table~\ref{tab:generation_raw} further illustrate this gap: DynamicCity~\citep{bian2025dynamiccity} achieves
the best 3D FID and precision, whereas GenieDrive~\citep{yang2026geniedrive} leads paired accuracy and
3D recall, yet both still exhibit decreasing frame-wise accuracy. 
These results indicate that existing methods still struggle to use observed
scene information to preserve correct scene content and dynamics while
maintaining temporal consistency throughout UAV 4D occupancy generation,
particularly at longer prediction horizons.

\begin{figure}[t]
\centering
\includegraphics[width=\linewidth]{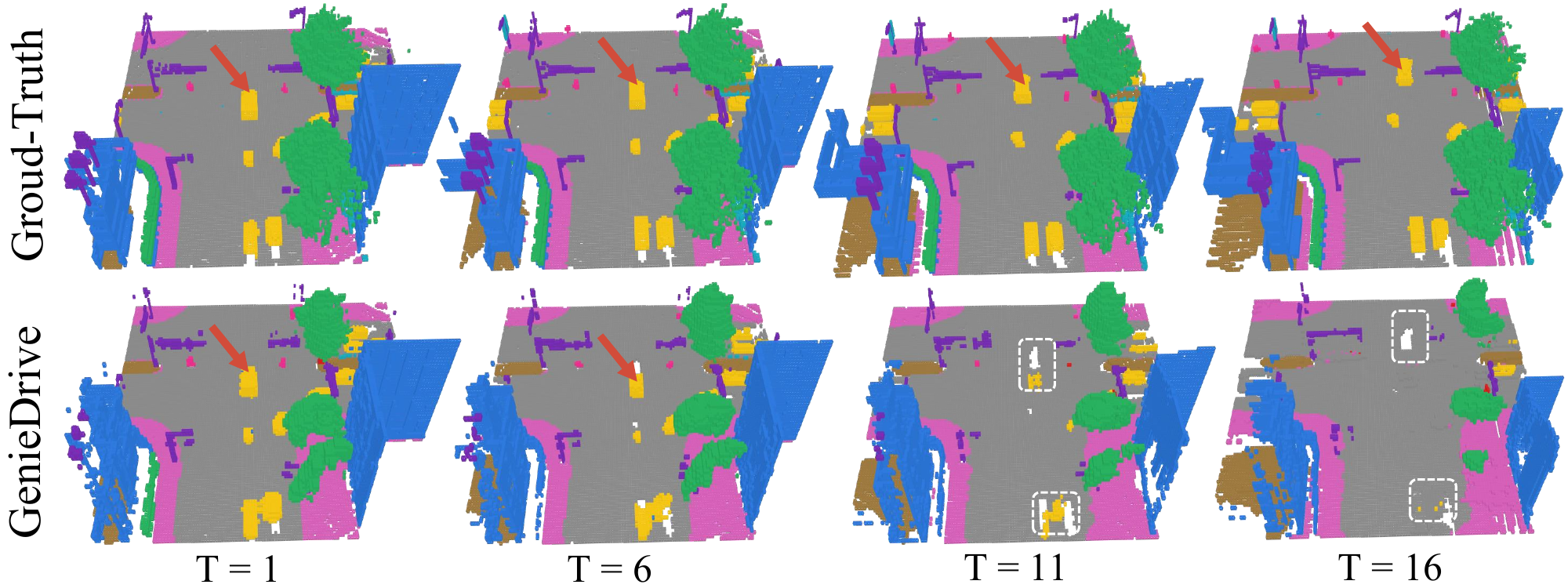}
\vspace{-0.6cm}
\caption{\textbf{Qualitative comparison of 4D semantic occupancy generation.}
Ground-truth occupancy (top) and GenieDrive outputs (bottom) are shown at
frames $T=1,6,11,$ and $16$.}
\label{fig:qualitative_generation}
\vspace{-0.5cm}
\end{figure}

\noindent\textbf{UAV 
Conditional Control.}
We evaluate whether generated UAV occupancy sequences follow specified
trajectories and commands through trajectory recovery and command recognition,
respectively. The results reveal limitations in both forms of conditional
control. As shown in Table~\ref{tab:trajectory_control}, trajectory-conditioned
OccSora~\citep{wang2024occsora} and DynamicCity~\citep{bian2025dynamiccity}
still incur FDEs of 5.216\,m and 3.886\,m, respectively, indicating meter-scale
endpoint deviations from the reference trajectories. For command conditioning,
Fig.~\ref{fig:command_accuracy_radar} shows that even the strongest method,
GenieDrive~\citep{yang2026geniedrive}, achieves a joint recognition accuracy of
64.76\%, indicating difficulty in simultaneously matching planar, vertical,
and yaw commands. For methods without explicit motion conditions, these
scores serve as motion diagnostics. 
Reliable adherence to
trajectories and commands remains a major challenge for existing methods in
UAV occupancy generation.

\begin{table}[t]
\centering
\footnotesize
\setlength{\tabcolsep}{2pt}
\caption{\textbf{Trajectory recovery performance on the UAVX test set.} We
compare position, velocity, and orientation errors between trajectories
recovered from generated occupancy and ground truth.}
\vspace{-0.3cm}
\label{tab:trajectory_control}
\resizebox{\columnwidth}{!}{%
\begin{tabular}{lcccccc}
\toprule
\multirow{2}{*}{\textbf{Method}} & \textbf{ADE} & \textbf{FDE}
& \shortstack{\textbf{Velocity}\\\textbf{MAE}} & \shortstack{\textbf{Yaw}\\\textbf{MAE}} & \shortstack{\textbf{roll}\\\textbf{MAE}} & \shortstack{\textbf{pitch}\\\textbf{MAE}} \\
& \textbf{\boldmath (m) $\downarrow$} & \textbf{\boldmath (m) $\downarrow$}
& \textbf{\boldmath (m/s) $\downarrow$} & \textbf{\boldmath ($^\circ$) $\downarrow$} & \textbf{\boldmath ($^\circ$) $\downarrow$} & \textbf{\boldmath ($^\circ$) $\downarrow$} \\
\midrule
OccSora~\citep{wang2024occsora} & 2.618 & 5.216 & 1.415 & 2.52 & \best{2.52} & \second{1.96} \\
OccWorld~\citep{zheng2024occworld} & \best{1.527} & \best{3.095} & \best{1.044} & 2.040 & 2.545 & 1.999 \\
SemCity~\citep{lee2024semcity} & 3.681 & 6.396 & 4.560 & 3.74 & 3.31 & 3.20 \\
DynamicCity~\citep{bian2025dynamiccity} & 1.960 & 3.886 & 1.279 & 2.408 & 2.566 & \best{1.950} \\
UniScene~\citep{li2025uniscene} & \second{1.665} & \second{3.232} & 1.172 & \best{1.569} & 2.596 & 2.088 \\
GenieDrive~\citep{yang2026geniedrive} & 1.834 & 3.807 & \second{1.109} & \second{1.931} & \second{2.536} & 2.058 \\
\bottomrule
\end{tabular}}
\vspace{-0.3cm}
\end{table}

\subsection{Qualitative Results}
\label{sec:qualitative_results}

GenieDrive~\citep{yang2026geniedrive} captures the
coarse road layout but does not consistently preserve foreground structure
across the generated frames (Fig.~\ref{fig:qualitative_generation}). In particular, objects visible at $T=1$ and
$T=6$ become incomplete or disappear at $T=11$ and $T=16$. Viewed as a whole, the
generated sequence preserves the broad scene layout but tends to lose geometric
detail and dynamic content, reflecting the difficulty of maintaining spatial
fidelity and temporal consistency under continuously changing aerial viewpoints.
Together with the quantitative results, these observations indicate that
occupancy generation methods developed for ground environments still struggle
to handle UAV motion, highlighting the need to develop methods tailored to UAV
scenarios. To this end, we provide the UAVX platform, which enables continuous
collection of synchronized observations, UAV poses, dynamic actor states, and
semantic occupancy. The platform supports systematic investigation of these
limitations and the development of more accurate and temporally consistent 4D
UAV world models.

%
%
%
%

\section{Conclusion}
In this work, we introduced UAVX, a simulation-based data collection platform for 4D semantic occupancy generation under continuous 6-DoF UAV motion. Using the collected data, we benchmarked six representative methods on occupancy reconstruction, future generation, and conditional control. The results show that accurate and temporally consistent 4D occupancy generation and reliable adherence to trajectories and commands remain major challenges in UAV scenarios. These challenges motivate motion-aware temporal modeling and improved trajectory and command conditioning as important directions for future research. By providing synchronized data and a unified evaluation protocol, UAVX lays a foundation for developing more accurate, temporally consistent, and controllable UAV world models.

\subsection*{LLM Usage Statement}
In this work, we used generative AI tools 
to assist in writing and editing software code, and to edit the manuscript for clarity, grammar, and readability. We did not use generative AI tools to generate synthetic datasets, develop theoretical models or conceptual frameworks, formulate or prove mathematical claims, propose or refine hypotheses, design or evaluate research methodology or experiments, clean or reformat datasets, perform qualitative or thematic analysis, or interpret results. All other required disclosure tasks are not applicable to this work. We reviewed and verified all AI-assisted translations, code, and manuscript edits for accuracy, correctness, and consistency with the research. We take full responsibility for the final content of this work, including all text, claims, and artifacts produced with the aid of generative AI.

{
    \small
    \bibliographystyle{ieeenat_fullname}
    \bibliography{main}
}

\clearpage
\appendix
\maketitlesupplementary



\section{Benchmark Specification}
\label{app:protocol}

Below we summarize the fixed evaluation protocol and reproducibility metadata
used in our experiments on the dataset collected with the UAVX platform,
including the coordinate convention, voxel discretization, temporal horizon,
task conditioning modes, and feature extractors.
\begingroup
\small
\begin{verbatim}
coordinate_frame: gravity-aligned yaw;
  origin=drone_position;
  x=forward, y=left, z=world_up;
  roll/pitch excluded from voxel grid
voxel_range_m: [-25.6, -25.6, -30.0,
                25.6,  25.6,  10.0]
voxel_size_m: [0.4, 0.4, 0.625]
grid_shape: [128, 128, 64]
sampling_hz: 10.0
sequence_frames: 16
sequence_seconds: 1.5
empty_id: 0
ignore_ids: [11]
condition_type: track-specific
  options: reconstruction|unconditional|
    history|layout|trajectory|command
feature_extractor_2d: InceptionV3 pool3
  + VGG16 last-conv pool;
  ImageNet1K_V1 initialization
  with UAVX train fine-tuning;
feature_extractor_3d: SPVNAS MinkowskiUNet
  stage4 global-average-pool;
num_eval_samples: 5940
random_seeds: [0, 1, 2]
\end{verbatim}
\endgroup

\section{Evaluation Metric Details}
\label{app:metric_derivations}

This section gives the detailed construction of the reconstruction and
temporal-consistency metrics used in Sections~\ref{sec:evaluation}. All
operations are performed inside the common valid region after applying the
frozen voxel mask and coordinate convention.

\subsection{Surface \texorpdfstring{$F@1v$}{F@1v}}

Surface $F@1v$ measures boundary reconstruction quality at a one-voxel
physical tolerance. The overall score for a clip is
\begin{equation}
F@1v=\frac{1}{|\mathcal T_{\rm valid}|}
\sum_{t\in\mathcal T_{\rm valid}}F_t^{1v},
\label{eq:surface_aggregation_derivation}
\end{equation}
where $\mathcal T_{\rm valid}$ contains the frames with a defined surface
score, and $P_t^{1v}$ and $R_t^{1v}$ are the surface precision and recall at
frame $t$. We first average over valid frames within each clip, then
macro-average the clip scores. The components of this expression are computed
as follows.

\noindent\textbf{Frame-level score.}
The contribution of frame $t$ is the harmonic mean of its surface precision
and recall:
\begin{equation}
F_t^{1v}=\frac{2P_t^{1v}R_t^{1v}}
{P_t^{1v}+R_t^{1v}}.
\label{eq:surface_harmonic_derivation}
\end{equation}
We set $F_t^{1v}=0$ when exactly one surface is empty or when the denominator
is zero. If both surfaces are empty, the score is N/A and the frame is
excluded from $\mathcal T_{\rm valid}$. These conventions also apply to the
summand in Eq.~\ref{eq:surface_aggregation_derivation}.

\noindent\textbf{Surface precision and recall.}
Let $P_t$ and $G_t$ denote the predicted and ground-truth surface point sets
at frame $t$. For nonempty surface pairs, we compute
\begin{equation}
\left\{
\begin{aligned}
P_t^{1v}&=\frac{1}{|P_t|}\sum_{p\in P_t}
\mathbf 1\left[d(p,G_t)\le\tau\right],\\
R_t^{1v}&=\frac{1}{|G_t|}\sum_{g\in G_t}
\mathbf 1\left[d(g,P_t)\le\tau\right].
\end{aligned}
\right.
\label{eq:surface_pr_derivation}
\end{equation}
Here $d$ is the nearest-neighbor distance defined below, $\tau$ is the matching
tolerance, and $\mathbf 1[\cdot]$ is the indicator function. Precision counts
predicted points whose nearest reference point is within $\tau$ and divides
by $|P_t|$; recall reverses this test and divides by $|G_t|$. These directed
tests allow multiple points on one surface to use the same nearest counterpart.
Precision penalizes predicted surface points without a nearby reference point,
whereas recall penalizes missing reference surface points.

\noindent\textbf{Surface points and nearest-neighbor distances.}
We construct $P_t$ and $G_t$ from the physical centers of valid occupied
voxels with at least one free 6-neighbor. Surface voxels adjacent to invalid
in-grid voxels are removed, and the grid exterior is treated as free. With
point coordinates expressed in metres, the directed Euclidean distances are
\begin{equation}
\begin{aligned}
d(p,G_t)&=\min_{g\in G_t}\|p-g\|_2,\\
d(g,P_t)&=\min_{p\in P_t}\|g-p\|_2.
\end{aligned}
\label{eq:surface_nearest_distances}
\end{equation}
Thus, each indicator in Eq.~\ref{eq:surface_pr_derivation} checks whether the
closest point on the opposite surface is within the physical tolerance.

\noindent\textbf{Matching tolerance and voxel dimensions.}
We define the one-voxel surface matching tolerance using the largest physical
voxel edge length:
\begin{equation}
\tau=\max(v_x,v_y,v_z).
\label{eq:surface_voxel_tolerance}
\end{equation}
The quantities $v_x$, $v_y$, and $v_z$ are the physical edge lengths of one
voxel along the $x$, $y$, and $z$ axes, respectively, measured in metres.
For spatial bounds $[x_{\min},x_{\max}]$, $[y_{\min},y_{\max}]$, and
$[z_{\min},z_{\max}]$, and voxel counts $N_x$, $N_y$, and $N_z$ along the
corresponding axes, these lengths are defined as
\begin{equation}
\begin{aligned}
v_x &= \frac{x_{\max}-x_{\min}}{N_x},\\
v_y &= \frac{y_{\max}-y_{\min}}{N_y},\\
v_z &= \frac{z_{\max}-z_{\min}}{N_z}.
\end{aligned}
\label{eq:physical_voxel_sizes}
\end{equation}
Using the largest edge length sets a common Euclidean-distance tolerance at
the coarsest grid spacing, allowing a displacement of one voxel along any
single axis. Together, these definitions make the metric
sensitive to boundary shifts, over-thick surfaces, and small structures even
when volumetric IoU remains relatively high.

\subsection{Change-region IoU}

Change-region IoU measures whether the predicted sequence reproduces reference
occupancy changes after compensating for UAV ego-motion. The overall score
for a clip is
\begin{equation}
\mathrm{ChgIoU}=\frac{1}{|\mathcal T_{\rm chg}|}
\sum_{t\in\mathcal T_{\rm chg}}\mathrm{ChgIoU}_t,
\label{eq:change_aggregation_derivation}
\end{equation}
where $\mathrm{ChgIoU}_t$ is the score for adjacent frames $(t,t+1)$, and
$\mathcal T_{\rm chg}$ contains the pairs with a non-empty valid change-mask
union. For a clip of $T$ frames, there are $T-1$ candidate pairs. The
components of this expression are computed as follows.

\noindent\textbf{Pair-level intersection-over-union.}
For each valid pair, we compare the predicted change region
$\Delta_t(\hat Y)$ with the reference change region $\Delta_t(Y)$:
\begin{equation}
\mathrm{ChgIoU}_t=
\frac{|\Delta_t(\hat Y)\cap\Delta_t(Y)|}
{|\Delta_t(\hat Y)\cup\Delta_t(Y)|},
\label{eq:change_iou_derivation}
\end{equation}
The numerator counts voxels identified as changed in both sequences, and the
denominator counts voxels identified as changed in either sequence. A pair
with an empty union is excluded from $\mathcal T_{\rm chg}$. Higher scores
indicate better agreement between predicted and reference changes.

\noindent\textbf{Change-region masks.}
Let $Y_t$ and $\hat Y_t$ denote the ground-truth and predicted semantic
occupancy grids at frame $t$. For either occupancy sequence $Z$, its change
region is
\begin{equation}
\Delta_t(Z)=\mathbf 1\left[Z_t\ne W_t(Z_{t+1})\right]\cap\Omega_t.
\label{eq:change_mask_derivation}
\end{equation}
Here $W_t$ aligns the next frame with the current frame, and $\Omega_t$ is
their common valid region. The indicator marks voxels whose semantic labels
differ after alignment; intersecting with $\Omega_t$ restricts the comparison
to valid correspondences. We apply the same alignment and valid region to
the predicted and reference sequences.

\noindent\textbf{Pose alignment and the valid region.}
The relative transform maps coordinates from the next ego frame into the
current ego frame:
\begin{equation}
T_{t\leftarrow t+1}=
T_{\mathrm{world}\leftarrow\mathrm{ego},t}^{-1}
T_{\mathrm{world}\leftarrow\mathrm{ego},t+1}.
\label{eq:change_pose_derivation}
\end{equation}
Here $T_{\mathrm{world}\leftarrow\mathrm{ego},t}$ maps ego-frame coordinates
at time $t$ into world coordinates. The operator $W_t$ applies this full
$\mathrm{SE}(3)$ transform using nearest-neighbor label warping, removes
out-of-bounds voxels, and returns the common valid region $\Omega_t$. Full-pose
alignment accounts for translation, altitude, roll, pitch, and yaw so that
ego-motion-induced changes are separated from actual scene dynamics.

\subsection{BG-Cons.}

BG-Cons. measures the temporal stability of the predicted static background
after compensating for UAV ego-motion. The overall score for a clip of $T$
frames is
\begin{equation}
\mathrm{BG\mbox{-}Cons.}=\frac{1}{T-1}\sum_{t=1}^{T-1}b_t,
\label{eq:bg_aggregation_derivation}
\end{equation}
where $b_t$ is the class-averaged background consistency for adjacent frames
$(t,t+1)$. The components of this expression are computed as follows.

\noindent\textbf{Class-wise averaging.}
For each frame pair, we average the consistency scores of the static classes:
\begin{equation}
b_t=\frac{1}{|S|}\sum_{s\in S}b_{t,s},
\label{eq:bg_pair_aggregation}
\end{equation}
where $S$ is the frozen set of static classes and $b_{t,s}$ is the aligned
overlap score for class $s$. Each class receives equal weight, preventing
large road or building regions from dominating thin static categories such
as poles and barriers.

\noindent\textbf{Aligned class overlap.}
The score for class $s$ compares its current-frame mask with its next-frame
mask warped into the current coordinate system:
\begin{equation}
b_{t,s}=\mathrm{IoU}_{\Omega_t}\!\left(B_t^s,
\mathrm{Warp}(B_{t+1}^s,T_{t\leftarrow t+1})\right).
\label{eq:bg_class_derivation}
\end{equation}
Here $\mathrm{IoU}_{\Omega_t}$ divides the intersection of the two masks by
their union, restricting both counts to the common valid region $\Omega_t$.
The intersection counts voxels assigned to class $s$ in both aligned frames,
and the union counts voxels assigned to $s$ in either frame. Higher overlap
indicates more stable background predictions.

\noindent\textbf{Static-class masks.}
For the predicted semantic occupancy grid $\hat Y_t$, the binary mask
$B_t^s=\mathbf 1[\hat Y_t=s]$ selects voxels assigned to static class $s$.
The mask $B_{t+1}^s$ is constructed in the same way from the next predicted
frame. Both masks therefore describe the temporal consistency of the
prediction sequence.

\noindent\textbf{Pose alignment and the valid region.}
The relative transform maps the next ego frame into the current ego frame:
\begin{equation}
T_{t\leftarrow t+1}=
T_{\mathrm{world}\leftarrow\mathrm{ego},t}^{-1}
T_{\mathrm{world}\leftarrow\mathrm{ego},t+1}.
\label{eq:bg_pose_derivation}
\end{equation}
Here $T_{\mathrm{world}\leftarrow\mathrm{ego},t}$ maps ego-frame coordinates
at time $t$ into world coordinates. The operator $\mathrm{Warp}$ applies this
full $\mathrm{SE}(3)$ transform with nearest-neighbor labels. The common valid
region $\Omega_t$ is the intersection of the current validity mask and the
warped next-frame validity mask; out-of-bounds voxels are excluded. This
alignment accounts for translation, altitude, roll, pitch, and yaw before
evaluating background stability.

\subsection{FGSC}

FGSC measures the temporal stability of dynamic-instance shapes after
aligning their motion. The overall score for a clip is
\begin{equation}
\mathrm{FGSC}=\frac{1}{|\mathcal T_{\rm valid}|}
\sum_{t\in\mathcal T_{\rm valid}}\mathrm{FGSC}_t,
\label{eq:fg_derivation}
\end{equation}
where $\mathrm{FGSC}_t$ is the score for adjacent frames $(t,t+1)$, and
$\mathcal T_{\rm valid}$ contains the frame pairs with at least one valid
matched instance. The components of this expression are computed as follows.

\noindent\textbf{Pair-level instance averaging.}
For each valid pair, we average the shape-consistency scores of its matched
instances:
\begin{equation}
\mathrm{FGSC}_t=\frac{1}{|K_t|}\sum_{k\in K_t}f_{t,k},
\label{eq:fg_pair_aggregation}
\end{equation}
where $K_t$ is the eligible instance set for the pair and $f_{t,k}$ is the
aligned overlap score of instance $k$. Each matched instance receives equal
weight within its pair, and each valid pair receives equal weight in the
overall score. If $K_t$ is empty, the pair is excluded from
$\mathcal T_{\rm valid}$ rather than assigned zero.

\noindent\textbf{Aligned-instance overlap.}
For each eligible instance, we compute
\begin{equation}
f_{t,k}=\mathrm{IoU}\!\left(I_t^k,\mathrm{Align}(I_{t+1}^k)\right).
\label{eq:fg_instance_iou}
\end{equation}
Here $I_t^k$ is the voxel mask of dynamic instance $k$ in frame $t$, and
$\mathrm{Align}(I_{t+1}^k)$ is its next-frame mask transformed into the same
canonical object frame. IoU divides the intersection of the aligned masks by
their union: the numerator counts voxels occupied in both masks, and the
denominator counts voxels occupied in either mask. Higher overlap indicates
better preservation of the instance shape.

\noindent\textbf{Instance association and eligibility.}
The evaluator associates dynamic instances between adjacent frames using the
frozen class, overlap, and distance thresholds. Only successfully matched
vehicle and pedestrian instances with a non-empty aligned mask union enter
$K_t$. This ensures that each $f_{t,k}$ compares the same associated instance
across the two frames and has a defined denominator.

\noindent\textbf{Canonical object alignment.}
The masks of each matched instance are rasterized in a common canonical object
frame. Centroids remove translation, and principal axes remove rotation, so
that $I_t^k$ and $\mathrm{Align}(I_{t+1}^k)$ can be compared in that frame.
This construction penalizes shape collapse, stretching, and local flicker while
not penalizing a physically valid object translation.

\subsection{SemFlicker}

SemFlicker measures predicted semantic label changes in regions where the
reference scene should remain stable. The overall score for a clip is
\begin{equation}
\mathrm{SemFlicker}=\frac{1}{|\mathcal T_{\rm valid}|}
\sum_{t\in\mathcal T_{\rm valid}}\mathrm{SemFlicker}_t,
\label{eq:semantic_flicker_aggregation_derivation}
\end{equation}
where $\mathrm{SemFlicker}_t$ is the score for adjacent frames $(t,t+1)$, and
$\mathcal T_{\rm valid}=\{t:\,|\mathrm{Stable}_t|>0\}$ contains pairs with a
non-empty stable region. Each valid pair receives equal weight; a pair with
no stable voxels is excluded rather than assigned zero. Lower scores indicate
fewer temporal label changes. The components are computed as follows.

\noindent\textbf{Pair-level flicker rate.}
For each valid pair, we compute the fraction of stable voxels whose predicted
semantic labels change after alignment:
\begin{equation}
\mathrm{SemFlicker}_t=
\frac{\displaystyle\sum_{v\in\mathrm{Stable}_t}
\mathbf 1\!\left[\hat Y_t(v)\ne W_t(\hat Y_{t+1})(v)\right]}
{|\mathrm{Stable}_t|},
\label{eq:semantic_flicker_pair_derivation}
\end{equation}
Here $\hat Y_t$ and $\hat Y_{t+1}$ are the predicted semantic occupancy grids,
$W_t$ warps the next frame into the current frame, and $\mathbf 1[\cdot]$ is
the indicator function. The numerator counts stable voxels whose predicted
labels differ between the aligned frames, and the denominator is the number
of stable voxels in that pair.

\noindent\textbf{Stable-region mask.}
The evaluation region is selected using the ground-truth sequence:
\begin{equation}
\mathrm{Stable}_t=\Omega_t\cap\{Y_t=W_t(Y_{t+1})\}
\cap\mathrm{StaticRegion}_t.
\label{eq:stable_region_derivation}
\end{equation}
Here $Y_t$ is the ground-truth semantic occupancy grid, $\Omega_t$ is the
common valid region after ego-motion alignment, and $\mathrm{StaticRegion}_t$
is the static-scene region in frame $t$. A voxel is retained only if it is
valid in both aligned frames, belongs to the static region, and has the same
ground-truth label at both times. The ground-truth equality condition removes
regions where the scene genuinely changes before measuring prediction flicker.

\noindent\textbf{Static-scene selection and alignment.}
Using the frozen set $S$ of static classes, the static region is
$\mathrm{StaticRegion}_t=\{v:Y_t(v)\in S\}$. The operator $W_t$ applies the
full relative $\mathrm{SE}(3)$ transform in Eq.~\ref{eq:bg_pose_derivation}
with nearest-neighbor labels. The same transform is applied to the next-frame
prediction, ground truth, and validity mask. The common valid region
$\Omega_t$ intersects the current validity mask with the warped next-frame
validity mask, excluding out-of-bounds voxels. Together, these masks exclude
newly revealed space, invalid voxels, and legitimate object motion from the
flicker calculation.

\subsection{Geometric Reconstruction Metrics}
\label{app:reconstruction_geometry}

This subsection specifies how the geometric reconstruction metrics reported
in the supplementary reconstruction experiments
(Section~\ref{app:reconstruction_results},
Table~\ref{tab:reconstruction_geometry}) are computed. These diagnostics
assess occupied-voxel correctness and surface localization.
The overall binary occupancy precision and recall are
\begin{equation}
\begin{aligned}
\mathrm{OccP}&=\frac{TP_{\rm occ}}{TP_{\rm occ}+FP_{\rm occ}},\\
\mathrm{OccR}&=\frac{TP_{\rm occ}}{TP_{\rm occ}+FN_{\rm occ}}.
\end{aligned}
\label{eq:occupied_precision_recall}
\end{equation}
The surface-distance diagnostics for each clip are
\begin{equation}
\begin{aligned}
\mathrm{SAcc}&=\frac{1}{|\mathcal T_{\rm surf}|}
\sum_{t\in\mathcal T_{\rm surf}}\mathrm{SAcc}_t,\\
\mathrm{SComp}&=\frac{1}{|\mathcal T_{\rm surf}|}
\sum_{t\in\mathcal T_{\rm surf}}\mathrm{SComp}_t,\\
\mathrm{Chamfer}\text{--}L_1&=\frac{\mathrm{SAcc}+\mathrm{SComp}}{2}.
\end{aligned}
\label{eq:surface_distance_aggregation}
\end{equation}
Here $\mathcal T_{\rm surf}$ contains frames with both surfaces nonempty.
Frames with either surface empty have undefined distance scores and are
excluded. The dataset result is the macro-average over clips with defined
scores. The quantities in these formulas are computed as follows.

\noindent\textbf{Occupied-voxel counts.}
We collapse all non-Free semantic classes into a binary occupied class and
pool counts over valid test voxels. The true-positive count $TP_{\rm occ}$
counts voxels occupied in both prediction and reference. The false-positive
count $FP_{\rm occ}$ counts predicted occupied voxels whose reference is free,
and the false-negative count $FN_{\rm occ}$ counts reference occupied voxels
predicted as free. Thus, $TP_{\rm occ}+FP_{\rm occ}$ is the number of predicted
occupied voxels, while $TP_{\rm occ}+FN_{\rm occ}$ is the number of reference
occupied voxels. OccP measures the fraction of predicted occupancy that is
correct, and OccR measures the fraction of reference occupancy recovered.
A ratio with a zero denominator is reported as N/A. The ratios are reported
as percentages and are distinct from the feature-distribution
$P_{2D}/R_{2D}$ and $P_{3D}/R_{3D}$, which measure generated-sample fidelity
and coverage in feature space.

\noindent\textbf{Frame-level surface distances.}
Let $P_t$ and $G_t$ denote the predicted and ground-truth surface point sets
at frame $t$, and let $d$ denote the physical nearest-neighbor distance.
For nonempty surface pairs, the frame-level scores are
\begin{equation}
\begin{aligned}
\mathrm{SAcc}_t &= \frac{1}{|P_t|}\sum_{p\in P_t}d(p,G_t),\\
\mathrm{SComp}_t &= \frac{1}{|G_t|}\sum_{g\in G_t}
    d(g,P_t).
\end{aligned}
\label{eq:surface_distance_diagnostics}
\end{equation}
Surface accuracy (SAcc) averages the distance from each predicted surface
point to its nearest reference point, exposing unsupported predicted surfaces.
Surface completeness (SComp) reverses this direction, exposing missing
reference surfaces. Frame-level Chamfer--$L_1$ is the arithmetic mean of
$\mathrm{SAcc}_t$ and $\mathrm{SComp}_t$; averaging it over the same valid
frames gives the clip-level expression in
Eq.~\ref{eq:surface_distance_aggregation}.

\noindent\textbf{Surface points and physical distances.}
We take the centers of valid occupied voxels with at least one free 6-neighbor
as $P_t$ and $G_t$. Surface voxels adjacent to invalid in-grid voxels are
discarded, and the grid exterior is treated as free. Point coordinates use the
physical voxel spacings $(v_x,v_y,v_z)$, and the nearest-neighbor distances
$d(p,G_t)$ and $d(g,P_t)$ are the Euclidean distances in metres defined in
Eq.~\ref{eq:surface_nearest_distances}. The distance diagnostics retain the
magnitude of each localization error; lower is better. The thresholded surface
scores $F@1v$ and $F@2v$ use the corresponding voxel-based tolerances defined
by the evaluation protocol.

\begin{figure*}[t]
\centering
\includegraphics[width=\linewidth]{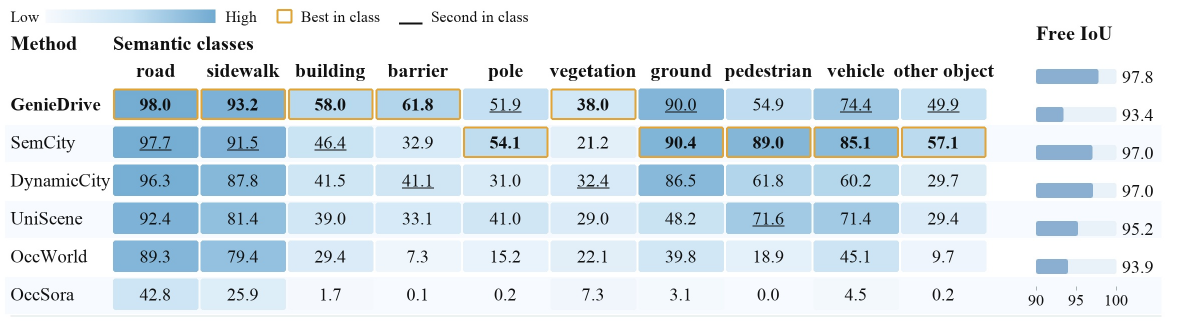}
\vspace{-0.65cm}
\caption{\textbf{Per-class semantic reconstruction IoU (\%).} The heatmap reports class-wise IoU under the frozen semantic taxonomy,
while the right panel reports Free IoU separately. Higher values indicate
better reconstruction; color intensity encodes IoU, orange boxes mark the best
value in each class, and underlining marks the second-best value.}
\label{fig:vae_per_class}
\end{figure*}

\subsection{Command Recognition Accuracy}
\label{app:command_metric_derivation}

Command recognition evaluates whether a generated occupancy clip follows the
requested planar, vertical, and yaw commands. The overall command-following
score is
\begin{equation}
S_{\rm cmd}=\frac12S_{\rm axis}+\frac12S_{\rm joint},
\label{eq:command_final_score_derivation}
\end{equation}
where $S_{\rm axis}$ summarizes normalized accuracy across the three command
axes, and $S_{\rm joint}$ is the normalized accuracy of the complete command
tuple. The equal weights give axis-wise behavior and complete tuple adherence
the same influence. Higher scores indicate more reliable command following.
The components are computed as follows.

\noindent\textbf{Normalized component scores.}
We first normalize each raw accuracy against its chance rate, then average
the normalized axis scores:
\begin{equation}
\begin{aligned}
S_{\rm axis}&=\frac{1}{|\mathcal A|}\sum_{a\in\mathcal A}Q(A_a;c_a),\\
S_{\rm joint}&=Q(A_{\rm joint};c_{\rm joint}).
\end{aligned}
\label{eq:command_normalized_components}
\end{equation}
Here $\mathcal A$ indexes the planar, vertical, and yaw axes; $A_a$ is the
raw macro accuracy for axis $a$, and $A_{\rm joint}$ is the raw exact-match
accuracy of the full tuple. The quantities $c_a$ and $c_{\rm joint}$ are
their respective chance rates, defined below.

\noindent\textbf{Chance-rate normalization.}
For a raw accuracy $x$ and chance rate $c$, the normalization is
\begin{equation}
Q(x;c)=100\operatorname{clip}\!\left(\frac{x-c}{1-c},0,1\right).
\label{eq:command_chance_normalization}
\end{equation}
Raw accuracies are fractions, and $Q$ maps chance-level recognition to zero
and perfect recognition to 100. The clipping operation bounds its argument
to $[0,1]$, so below-chance performance receives zero.

\noindent\textbf{Axis-wise macro accuracy.}
For each command axis, we average the recognition accuracies of its available
requested classes:
\begin{equation}
A_a=\frac{1}{|\mathcal C_a^+|}
\sum_{c\in\mathcal C_a^+}a_{a,c}.
\label{eq:command_axis_macro_derivation}
\end{equation}
Here $a_{a,c}$ is the accuracy for requested class $c$, and
$\mathcal C_a^+=\{c\in\mathcal C_a:N_{a,c}>0\}$ contains classes with at
least one requested clip. Classes with $N_{a,c}=0$ are unavailable and are
excluded rather than assigned zero. Equal class weights prevent frequent
commands from hiding poor recognition of less frequent commands.
Under the frozen test split all command classes are present, so
$\mathcal C_a^+=\mathcal C_a$.

\noindent\textbf{Joint exact-match accuracy.}
Joint accuracy averages the complete-tuple correctness indicator over the
$N$ evaluated clips:
\begin{equation}
\begin{aligned}
A_{\rm joint}&=\frac{1}{N}\sum_{i=1}^{N}j_i,\\
j_i&=\prod_{a\in\mathcal A}\mathbf 1[\hat y_{i,a}=y_{i,a}].
\end{aligned}
\label{eq:command_joint_accuracy_derivation}
\end{equation}
The indicator $j_i$ is one only when the planar, vertical, and yaw labels
are all correct for the same clip. Joint accuracy therefore measures exact
tuple adherence directly, without assuming independence between axes.

\noindent\textbf{Class-conditional recognition accuracy.}
For axis $a$ and requested class $c$, we compute
\begin{equation}
a_{a,c}=\frac{1}{N_{a,c}}\sum_{i\in\mathcal I_{a,c}}
\mathbf 1[\hat y_{i,a}=c],
\label{eq:command_class_accuracy}
\end{equation}
where $\mathbf 1[\cdot]$ is the indicator function. The set of clips requesting
that class and its size are
\begin{equation}
\mathcal I_{a,c}=\{i\in\{1,\ldots,N\}:y_{i,a}=c\},\qquad
N_{a,c}=|\mathcal I_{a,c}|.
\label{eq:command_class_subset}
\end{equation}
The numerator counts clips for which the recognizer returns the requested
class, and the denominator counts all clips requesting that class.
Table~\ref{tab:command_per_class} reports $100a_{a,c}$ in percent.

\noindent\textbf{Recognizer outputs, command axes, and chance rates.}
A frozen three-head recognizer is applied to each generated clip. For clip
$i$, the requested tuple is
$\mathbf y_i=(y_{i,\mathrm p},y_{i,\mathrm v},y_{i,\mathrm y})$, and the
recognizer output is
$\hat{\mathbf y}_i=(\hat y_{i,\mathrm p},\hat y_{i,\mathrm v},
\hat y_{i,\mathrm y})$. The command axes and class-set sizes are
\begin{equation}
\mathcal A=\{\mathrm p,\mathrm v,\mathrm y\},\qquad
|\mathcal C_{\mathrm p}|=5,\quad
|\mathcal C_{\mathrm v}|=3,\quad
|\mathcal C_{\mathrm y}|=3,
\label{eq:command_axis_sets}
\end{equation}
with class names listed in Table~\ref{tab:command_per_class}. The joint
command space is their Cartesian product, containing 45 possible tuples.
The corresponding chance rates are
\begin{equation}
c_{\mathrm p}=\frac15,\qquad
c_{\mathrm v}=\frac13,\qquad
c_{\mathrm y}=\frac13,\qquad
c_{\rm joint}=\frac1{45}.
\label{eq:command_chance_rates}
\end{equation}
The recognizer is trained only on ground-truth training clips and is frozen
during evaluation. Its validation accuracy is reported separately as a
calibration ceiling.

\begin{table}[t]
\centering
\caption{\textbf{Geometric reconstruction diagnostics.}
We compare occupied-voxel precision and recall with surface localization and
voxel-tolerance scores.}
\vspace{-0.3cm}
\label{tab:reconstruction_geometry}
\resizebox{\columnwidth}{!}{%
\begin{tabular}{lccccccc}
\toprule
\textbf{Method}
& \shortstack{\textbf{OccP}\\\textbf{\boldmath (\%) $\uparrow$}}
& \shortstack{\textbf{OccR}\\\textbf{\boldmath (\%) $\uparrow$}}
& \shortstack{\textbf{SAcc}\\\textbf{\boldmath (m) $\downarrow$}}
& \shortstack{\textbf{SComp}\\\textbf{\boldmath (m) $\downarrow$}}
& \shortstack{\textbf{Chamfer--$L_1$}\\\textbf{\boldmath (m) $\downarrow$}}
& \shortstack{\textbf{$F@1v$}\\\textbf{\boldmath (\%) $\uparrow$}}
& \shortstack{\textbf{$F@2v$}\\\textbf{\boldmath (\%) $\uparrow$}} \\
\midrule
OccSora~\citep{wang2024occsora} & 68.16 & 25.70 & 1.785 & 3.762 & 2.774 & 19.70 & 34.91 \\
OccWorld~\citep{zheng2024occworld} & 64.21 & 75.80 & 0.884 & 0.978 & 0.931 & 59.62 & 75.63 \\
SemCity~\citep{lee2024semcity} & 52.82 & \best{93.84} & 1.069 & \second{0.484} & 0.777 & 66.16 & 77.35 \\
DynamicCity~\citep{bian2025dynamiccity} & 81.55 & 76.12 & 0.352 & 0.501 & \second{0.427} & \second{78.30} & \second{91.88} \\
UniScene~\citep{li2025uniscene} & \best{88.06} & 68.44 & \best{0.250} & 0.734 & 0.492 & 75.64 & 88.75 \\
GenieDrive~\citep{yang2026geniedrive} & \second{86.35} & \second{82.65} & \second{0.280} & \best{0.355} & \best{0.318} & \best{85.65} & \best{94.38} \\
\bottomrule
\end{tabular}}
\end{table}

\begin{figure*}[t]
\centering
\includegraphics[width=\linewidth]{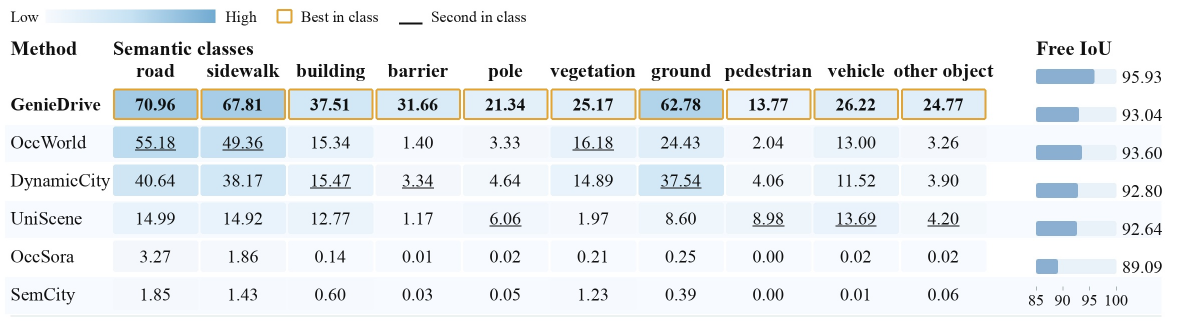}
\vspace{-0.65cm}
\caption{\textbf{Per-class semantic generation IoU (\%).} The heatmap reports class-wise IoU under the frozen semantic taxonomy,
while the right panel reports Free IoU separately. Higher values indicate
better generation fidelity; color intensity encodes IoU, orange boxes mark the
best value in each class, and underlining marks the second-best value.}
\label{fig:generation_per_class}
\end{figure*}

\begin{figure*}[t]
\centering
\includegraphics[width=\textwidth]{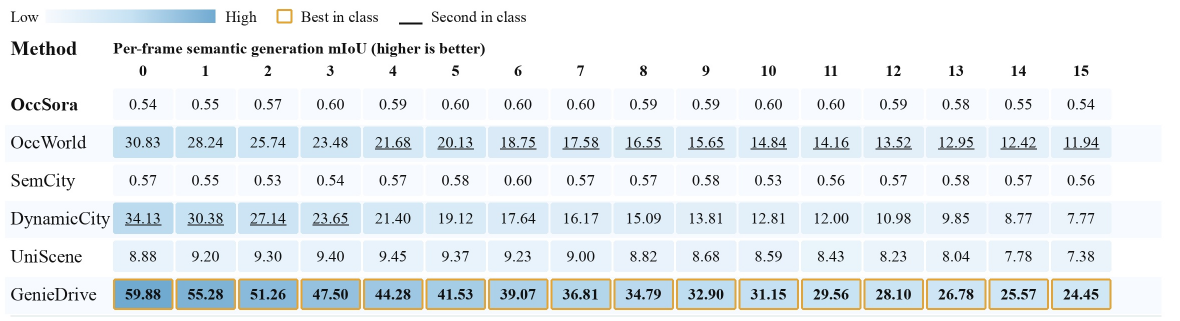}
\vspace{-0.65cm}
\caption{\textbf{Frame-wise semantic generation mIoU (\%).}
The heatmap reports semantic fidelity at each frame position in the 16-frame
horizon; higher values indicate better generation quality.}
\label{fig:appendix_miou_per_frame}
\end{figure*}

\subsection{Feature spaces and distributional evaluation}
\label{app:generation_distribution_metrics}

This subsection specifies the feature spaces and evaluation protocol used for the
distribution metrics in Section~\ref{sec:evaluation}. Real and generated
occupancy use the same frozen renderer, extractor weights, preprocessing, and
sample protocol. For each 16-frame clip, frame-level features are averaged
into one clip feature before computing distribution statistics; the current
test protocol contains 5,940 stride-1 clips.
For 2D evaluation, valid non-Free occupancy voxels are rendered with a fixed
semantic colormap. InceptionV3 provides a 2048-dimensional global-average-pool
feature for FID/KID and town-class probabilities for Inception Score, while
VGG-16 provides a 512-dimensional global-average-pool feature for
Precision/Recall. For 3D evaluation, a semantic MinkowskiUNet autoencoder with
SPVNAS topology provides a 256-dimensional stage4 feature for FID/KID and
Precision/Recall, together with mean voxel-class probabilities for Inception
Score. Inception Score, FID, and KID use their standard definitions cited in
the main text; this subsection specifies their representations and protocol.

Precision and Recall use a real-only PCA projection to stabilize covariance
estimation. The PCA mean and principal directions are fitted on real features
and then applied unchanged to both real and generated features. We retain 16
dimensions for the 2D VGG space and 10 dimensions for the 3D space. These
dimensions are fixed by a split-half self-check on real data at target
coverage 0.95. FID and KID use the original, unprojected features.
We use the standard Gaussian-ellipsoid Precision and Recall protocol without
changing its metric definition. In the retained feature space, we estimate
unbiased sample covariances and use a 0.95 chi-square coverage threshold.
Precision is the fraction of generated samples inside the real-data ellipsoid,
whereas Recall is the fraction of real samples inside the generated-data
ellipsoid. The two scores are reported separately for the 2D and 3D spaces;
higher values indicate better fidelity and coverage, respectively.

\begin{figure*}[t]
\centering
\includegraphics[width=\textwidth]{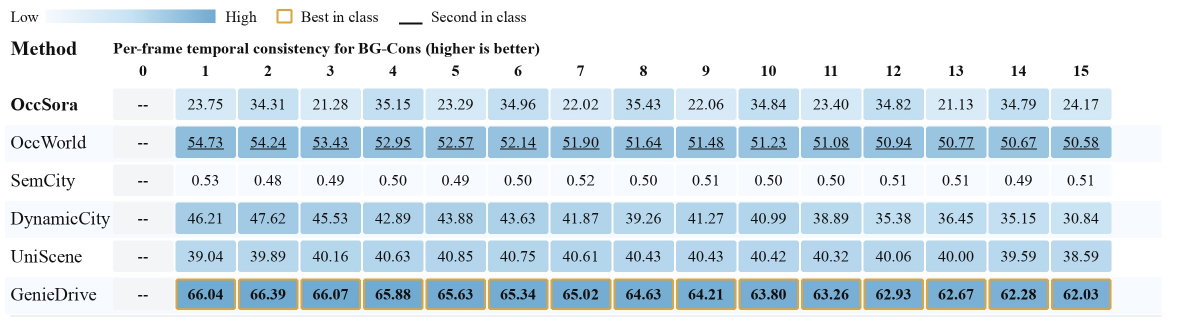}\\[4pt]
\includegraphics[width=\textwidth]{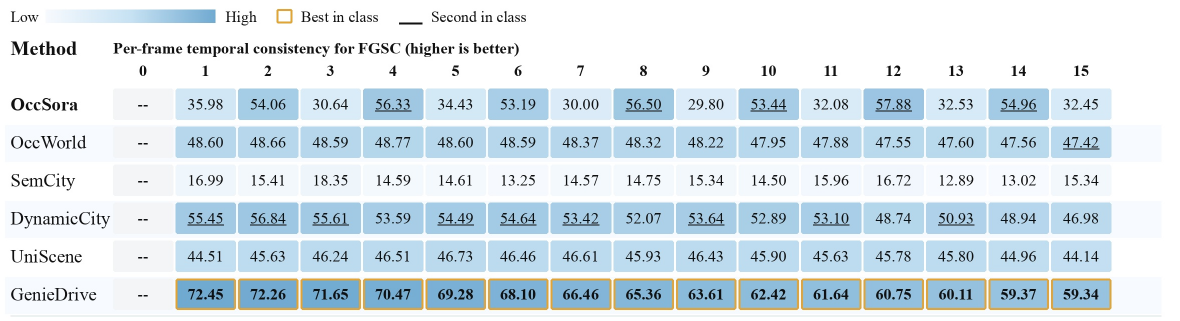}\\[4pt]
\includegraphics[width=\textwidth]{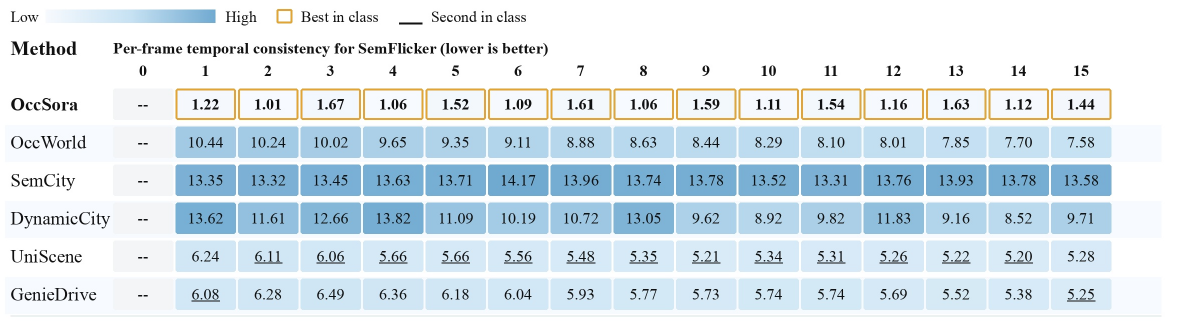}
\vspace{-0.65cm}
\caption{\textbf{Frame-wise temporal consistency.} From top to
bottom, the panels report BG-Cons., FGSC, and SemFlicker at each frame
position. Higher values are better for BG-Cons. and FGSC, whereas lower values
are better for SemFlicker. Column 0 is undefined because no preceding frame is
available.}
\label{fig:appendix_temporal_per_frame}
\end{figure*}

\section{Supplementary Experiments}

\subsection{Reconstruction Results}
\label{app:reconstruction_results}

\noindent\textbf{Per-class Semantic Reconstruction.} Figure~\ref{fig:vae_per_class} visualizes the per-class semantic reconstruction
IoU under the frozen 12-class taxonomy. Free and unknown voxels are excluded
from semantic mIoU; the rightmost bars report the free-region IoU separately.
The class-wise results suggest that reconstruction quality varies with spatial
extent and geometric complexity. Road and sidewalk are the two
highest-scoring semantic classes for every method, and ground also achieves
high IoU for several methods. These categories typically form broad,
spatially continuous surfaces with relatively regular geometry. GenieDrive
and SemCity both reach 90\% IoU or higher on all three, consistent with stronger
recovery of large, regular scene surfaces.

By comparison, compact objects and thin structures, such as pedestrians and
poles, show less consistent recovery across methods. For such structures, missing or
mislabeling a small number of voxels can affect a large fraction of the
represented object. The best pole IoU is only 54.1\%. Pedestrian performance
is more method-dependent: SemCity reaches 89.0\%, showing that strong recovery
is possible, while several other methods obtain much lower scores.
Spatial extent alone, however, does not explain all of these differences.
Vegetation and buildings can occupy extensive regions while containing more
complex three-dimensional structures and boundaries; their best IoUs are
38.0\% and 58.0\%, respectively. The class-level results therefore point to
two complementary challenges: preserving compact objects and thin structures,
and recovering complex three-dimensional geometry within large scene elements.

\begin{table*}[t]
\centering
\caption{\textbf{Per-command recognition accuracy (\%).} Columns report class-conditional recognition accuracy for the planar,
vertical, and yaw command axes; higher values indicate better recognition.}
\vspace{-0.3cm}
\label{tab:command_per_class}
\resizebox{\textwidth}{!}{%
\begin{tabular}{lccccccccccc}
\toprule
\multirow{2}{*}{\textbf{Method}} & \multicolumn{5}{c}{\textbf{Planar}}
& \multicolumn{3}{c}{\textbf{Vertical}} & \multicolumn{3}{c}{\textbf{Yaw}} \\
\cmidrule(lr){2-6} \cmidrule(lr){7-9} \cmidrule(lr){10-12}
& \textbf{Still} & \textbf{Forward} & \textbf{Backward}
& \textbf{Strafe-left} & \textbf{Strafe-right} & \textbf{Level}
& \textbf{Ascend} & \textbf{Descend} & \textbf{Straight} & \textbf{Left}
& \textbf{Right} \\
\midrule
OccSora~\citep{wang2024occsora} & 45.29 & 51.64 & 7.59 & 74.67 & 74.61 & 57.46 & 50.72 & 28.19 & 90.83 & 25.55 & 12.50 \\
OccWorld~\citep{zheng2024occworld} & 36.67 & 92.70 & \second{65.37} & 82.86 & 89.40 & \best{89.46} & 45.05 & \best{66.40} & 92.21 & 42.10 & \second{35.12} \\
SemCity~\citep{lee2024semcity} & \best{60.87} & 14.98 & 0.00 & 21.33 & 9.49 & 56.74 & 32.12 & 19.06 & 41.64 & 55.15 & 6.10 \\
DynamicCity~\citep{bian2025dynamiccity} & 30.37 & \best{99.34} & 41.67 & 84.57 & \best{99.56} & 56.56 & \best{80.23} & 11.17 & \second{96.69} & \best{56.62} & 27.38 \\
UniScene~\citep{li2025uniscene} & 49.28 & 74.92 & 29.44 & \best{96.76} & \second{96.69} & 62.47 & 57.59 & 44.68 & 94.18 & 40.07 & 23.07 \\
GenieDrive~\citep{yang2026geniedrive} & \second{55.31} & \second{93.78} & \best{83.70} & \second{94.29} & 88.74 & \second{88.80} & \second{60.22} & \second{61.08} & \best{97.10} & \second{56.07} & \best{45.54} \\
\bottomrule
\end{tabular}}
\end{table*}

\begin{table}[!htbp]
\centering
\caption{\textbf{Reconstruction efficiency.} FLOPs and latency are measured on 16-frame clips and include encoding and decoding.}
\vspace{-0.3cm}
\label{tab:efficiency_reconstruction}
\label{tab:efficiency_uavx}
\footnotesize
\setlength{\tabcolsep}{2pt}
\resizebox{\columnwidth}{!}{%
\begin{tabular}{@{}lcccccc@{}}
\toprule
\multirow{2}{*}{\textbf{Method}} & \textbf{Params} & \textbf{FLOPs} & \shortstack{\textbf{Train}\\\textbf{mem.}} & \shortstack{\textbf{Infer.}\\\textbf{mem.}} & \textbf{Latency} & \textbf{Throughput} \\
& \textbf{\boldmath (M) $\downarrow$} & \textbf{\boldmath (T) $\downarrow$} & \textbf{\boldmath (GB) $\downarrow$} & \textbf{\boldmath (GB) $\downarrow$} & \textbf{\boldmath (s/clip) $\downarrow$} & \textbf{\boldmath (clips/s) $\uparrow$} \\
\midrule
OccSora~\citep{wang2024occsora} & 162.54 & 3.06 & 12.49 & 3.35 & \second{0.15} & \second{6.566} \\
OccWorld~\citep{zheng2024occworld} & 14.61 & \second{1.30} & 14.96 & \second{2.01} & 0.39 & 2.556 \\
SemCity~\citep{lee2024semcity} & \best{0.50} & 11.73 & \second{9.18} & 5.83 & 0.50 & 1.985 \\
DynamicCity~\citep{bian2025dynamiccity} & \second{1.76} & 8.09 & 41.99 & 12.04 & 0.53 & 2.052 \\
UniScene~\citep{li2025uniscene} & 12.40 & \best{0.99} & 14.47 & 2.57 & \best{0.10} & \best{10.532} \\
GenieDrive~\citep{yang2026geniedrive} & 2.26 & 1.35 & \best{5.04} & \best{0.47} & 0.61 & 1.649 \\
\bottomrule
\end{tabular}}
\end{table}

\begin{table}[!htbp]
\centering
\caption{\textbf{Generation efficiency.} FLOPs and latency are measured on 16-frame clips and include sampling and voxel decoding.}
\vspace{-0.3cm}
\label{tab:efficiency_generation}
\footnotesize
\setlength{\tabcolsep}{2pt}
\resizebox{\columnwidth}{!}{%
\begin{tabular}{@{}lcccccc@{}}
\toprule
\multirow{2}{*}{\textbf{Method}} & \textbf{Params} & \textbf{FLOPs} & \shortstack{\textbf{Train}\\\textbf{mem.}} & \shortstack{\textbf{Infer.}\\\textbf{mem.}} & \textbf{Latency} & \textbf{Throughput} \\
& \textbf{\boldmath (M) $\downarrow$} & \textbf{\boldmath (T) $\downarrow$} & \textbf{\boldmath (GB) $\downarrow$} & \textbf{\boldmath (GB) $\downarrow$} & \textbf{\boldmath (s/clip) $\downarrow$} & \textbf{\boldmath (clips/s) $\uparrow$} \\
\midrule
OccSora~\citep{wang2024occsora} & 113.99 & 5.06 & 5.87 & 2.72 & 1.51 & \best{3.401} \\
OccWorld~\citep{zheng2024occworld} & 71.00 & \second{4.91} & 5.68 & \second{1.15} & 1.59 & 0.629 \\
SemCity~\citep{lee2024semcity} & 59.43 & 352.99 & \best{1.83} & 6.01 & 9.12 & 0.110 \\
DynamicCity~\citep{bian2025dynamiccity} & \second{45.72} & 72.19 & 16.18 & 10.78 & 1.58 & 0.863 \\
UniScene~\citep{li2025uniscene} & 63.19 & 33.31 & 10.81 & 2.79 & \second{1.41} & 0.726 \\
GenieDrive~\citep{yang2026geniedrive} & \best{2.26} & \best{1.35} & \second{5.04} & \best{0.47} & \best{0.61} & \second{1.649} \\
\bottomrule
\end{tabular}}
\end{table}

\noindent\textbf{Geometric Reconstruction Results.}
Table~\ref{tab:reconstruction_geometry} reveals that similar semantic overlap
can conceal substantial differences in geometric fidelity. For example,
SemCity and GenieDrive differ by less than 0.5 percentage points in semantic
mIoU (Table~\ref{tab:reconstruction_results}), yet their Chamfer--$L_1$
distances differ by more than a factor of two. A high mean semantic IoU can
therefore coexist with incomplete or unsupported geometry and imprecise
surfaces. The surface scores expose a further limitation: doubling the
physical matching tolerance from $\tau$ to $2\tau$ ($F@1v$ to $F@2v$) improves
the F-score by 8.7--16.0 percentage points across the six methods. The size of these gains
suggests that voxel-scale surface mismatch remains part of the residual
reconstruction error, including for the leading methods. These results
identify precise surface recovery as a remaining challenge alongside semantic
reconstruction, motivating better preservation of geometric completeness and
boundary location. Metric definitions are given in
Section~\ref{app:reconstruction_geometry}.

\subsection{Generation Results}

\noindent\textbf{Per-class Semantic Generation.} Figure~\ref{fig:generation_per_class} visualizes per-class semantic generation
IoU on the test split under the frozen 12-class taxonomy. Free and unknown
voxels are excluded from semantic mIoU, while the rightmost bars report
Free IoU separately. The class-wise pattern suggests that current generators
match broad, regular scene surfaces more successfully than thin structures
and complex spatial detail. Road and sidewalk are the two highest-scoring
semantic classes for every method, and the best road, sidewalk, and ground
IoUs all exceed 60\%. Poles remain more difficult to reproduce accurately,
while building and vegetation scores are also lower despite their potentially
large spatial extent. This pattern suggests that spatial extent alone is
insufficient to explain generation quality: preserving fine structures and
complex three-dimensional geometry remains challenging even when the broader
scene regions are reproduced more accurately.

Beyond these spatial differences, dynamic foreground categories exhibit a
particularly pronounced gap between reconstruction and generation.
Pedestrians and vehicles show the two largest decreases in class-wise best
IoU between Figures~\ref{fig:vae_per_class} and~\ref{fig:generation_per_class},
with generation maxima of only 13.77\% and 26.22\%, respectively. These actors
can move independently of the UAV, so generating their occupancy requires
reproducing their class and shape together with their changing locations
over time. The observed shortfall is consistent with an additional difficulty
in modeling dynamic actors beyond recovering their geometry in reconstruction.
These results motivate explicit modeling of actor evolution alongside the
surrounding scene geometry, since strong object reconstruction alone does
not ensure accurate generation of dynamic foreground content.

\noindent\textbf{Per-frame Semantic Generation mIoU.} Figure~\ref{fig:appendix_miou_per_frame} compares semantic generation mIoU
across the six methods at each of the 16 frame positions, revealing that strong
initial semantic fidelity is difficult to sustain throughout generation.
The three methods with the highest first-frame scores all decline
monotonically and retain only about 23--41\% of their initial mIoU at the final
position. This pattern indicates that agreement with the reference scene
deteriorates as the generated sequence progresses, even when its earliest
frames match the reference relatively well. Producing an accurate initial
scene and maintaining its correct evolution are therefore distinct challenges.
The nearly flat trends below 1\% mIoU reflect persistently poor semantic
agreement and should not be interpreted as successful preservation of the
reference semantic structure. These results highlight the need to maintain semantic fidelity over
the full generation horizon, motivating better modeling of scene evolution
alongside the spatial accuracy of individual frames.

\subsection{Temporal Consistency Results}

\noindent\textbf{Per-frame Temporal Consistency.} Figure~\ref{fig:appendix_temporal_per_frame} reports the adjacent-frame
temporal diagnostics as heatmaps. Column $t$ compares frames $t-1$ and $t$;
column 0 is undefined because there is no preceding frame. The heatmaps
reveal that lower semantic flicker can coexist with weaker structural
consistency as generation progresses. Several methods obtain lower
SemFlicker in the final frame pair than in the first valid pair, while both
BG-Cons. and FGSC also decrease, indicating that fewer label changes do not
necessarily imply better preservation of background regions or foreground
shapes. This distinction follows from the scope of SemFlicker, which measures
label changes within reference-stable static regions rather than agreement
with the reference scene itself. For example, OccSora has the lowest
SemFlicker at every evaluated pair, yet its semantic mIoU remains below 1\%
throughout the clip (Figure~\ref{fig:appendix_miou_per_frame}). Label stability
can therefore coexist with persistently poor semantic fidelity. These results
highlight the need to preserve background alignment and foreground shape
consistency together with reference fidelity throughout generation, motivating
joint modeling of spatial structure and scene evolution.

\subsection{Per-command recognition accuracy}
\label{app:per_command_recognition}

Table~\ref{tab:command_per_class} reports class-conditional recognition
accuracy for individual planar, vertical, and yaw commands. The results reveal
that recognition is strongly direction dependent, with heading changes
remaining difficult even when translational motion is recognized well. Five
of the six methods exceed 90\% accuracy for Straight, yet the highest Left
and Right yaw accuracies are only 56.62\% and 45.54\%, respectively. This
gap also appears in methods with high forward and lateral-motion accuracy,
suggesting that strong translational recognition does not guarantee reliable
heading control. Directional asymmetry extends across opposing commands:
all six methods score higher for Forward than Backward and for Left than
Right yaw. These patterns show that axis-level summaries can conceal
systematic weaknesses in particular motion directions, highlighting the need
for more balanced command responses and better modeling of heading changes
in generated occupancy sequences.

\subsection{Efficiency Comparison}
\label{app:efficiency}

Tables~\ref{tab:efficiency_reconstruction} and~\ref{tab:efficiency_generation}
compare model size, computation, memory usage, latency, and throughput for
reconstruction and generation on 16-frame clips. The results reveal that
compact models and low memory usage can still incur substantial computation
and long runtimes, making parameter count an incomplete indicator of practical
efficiency. During reconstruction, the smallest model requires the most FLOPs,
while the model with the lowest inference memory also has the longest latency.
The latter uses only 0.47\,GB of inference memory but takes 0.61\,s per clip,
compared with 0.10\,s for the fastest method. Resource demands also change
across stages: for five of the six methods, generation requires more FLOPs
and longer latency than reconstruction despite lower training memory usage.
This pattern shows that the additional computational cost of generation is
not captured by its training memory footprint. Together, these results
highlight distinct challenges in reducing memory demand and accelerating
occupancy processing, motivating a joint assessment of computation, memory,
latency, and throughput when comparing practical efficiency.

\end{document}